\documentclass{article}
\usepackage{microtype,graphicx,booktabs,hyperref}
\usepackage[preprint]{icml2027}
\usepackage{mathtools,amssymb,amsthm}
\newtheorem{theorem}{Theorem}
\newtheorem{proposition}[theorem]{Proposition}
\newtheorem{lemma}[theorem]{Lemma}
\newtheorem{corollary}[theorem]{Corollary}
\theoremstyle{definition}

\icmltitlerunning{Query Limits for Cost Reduction at Fixed Quality}
\newcommand{\E}{\mathbb{E}}
\newcommand{\Prb}{\mathbb{P}}
\newcommand{\R}{\mathbb{R}}

\newcommand{\ones}{\mathbf{1}}
\newcommand{\mc}[1]{\mathcal{#1}}
\newcommand{\pos}[1]{[#1]_+}
\ifdefined\pdfsuppressptexinfo\pdfsuppressptexinfo=-1\fi
\renewcommand{\today}{December 25, 2026}
\newcommand{\doi}[1]{doi: \href{https://doi.org/#1}{\nolinkurl{#1}}}
\hypersetup{pdfauthor={Honghui Du, Xin Li, Zhiguang Liu, Binyao Guo, Runze Liu},pdfsubject={}}
\begin{document}
\twocolumn[\icmltitle{Query Limits for Cost Reduction at Fixed Quality}
\begin{icmlauthorlist}
\icmlauthor{Honghui Du}{umn}
\icmlauthor{Xin Li}{ind}
\icmlauthor{Zhiguang Liu}{ind}
\icmlauthor{Binyao Guo}{umn}
\icmlauthor{Runze Liu}{umn}
\end{icmlauthorlist}
\icmlaffiliation{umn}{University of Minnesota, Minneapolis, MN, USA}
\icmlaffiliation{ind}{Independent Researcher}
\icmlcorrespondingauthor{Honghui Du}{du000211@umn.edu}
\icmlkeywords{query complexity, sequential decisions, optimal transport}
\vskip 0.2in
]
\printAffiliationsAndNotice{}
\begin{abstract}
We determine how many queries to a black-box policy are needed to lower its cost at fixed quality. Language model routers and cloud schedulers choose actions at changing prices, and the same quality would often cost less if each action were used when cheap. To find this saving, a wrapper around the policy must ask for its action probabilities at other prices, and each answer costs a call. If the means of $t$ quality measures must be kept per request, the exact threshold for a guaranteed saving is at most $t+1$ queries, for any number of prices and actions. Below it, every wrapper that keeps quality saves exactly zero at some policies that could be cheaper. With $t+1$ or more queries, a simple wrapper guarantees the best possible fraction of the attainable saving. At each policy, it saves at least a constant fraction of what any wrapper saves that uses as many queries and keeps quality; the constant depends only on the numbers of queries, prices, and actions. The reason is geometric: each choice is best on a convex set of exchange rates between quality and cost, and the policy is optimal exactly when all sets meet. When requests recur, logged runs replace queries. At independent prices, reassigning the logged actions keeps every mean at every run, and no such rule saves more from the same log. For any price sequence, a multiplier rule that raises the price of quality after a loss lets the total of a score fall by at most order $\sqrt T$ over $T$ runs. For six routers that report action probabilities, a second query raises the saving on competition problems by 1.5 to 9.0\% of cost at equal measured accuracy. For hourly cloud jobs, where quality is run time and prices depend on the past, reassignment lengthens a month of runs by up to 56\% and the multiplier rule by at most 3.5\%. In the median this rule saves 3.8 and 8.9\% for two policies and costs at most 0.4\% more for two others.
\end{abstract}

\section{Introduction}

A request to a language model marketplace is served at the token prices of whichever provider has capacity, and a cloud job that must start now pays the current spot prices \citep{pauley2026,openrouter2026,li2026service}. At these prices a \emph{policy} selects an action: a router picks an amount of reasoning, a scheduler picks a machine type. If the policy uses an expensive action just when this action costs most, using the same actions at better moments would give the same quality for less.

\begin{figure*}[t]
\centering
\includegraphics[width=\linewidth]{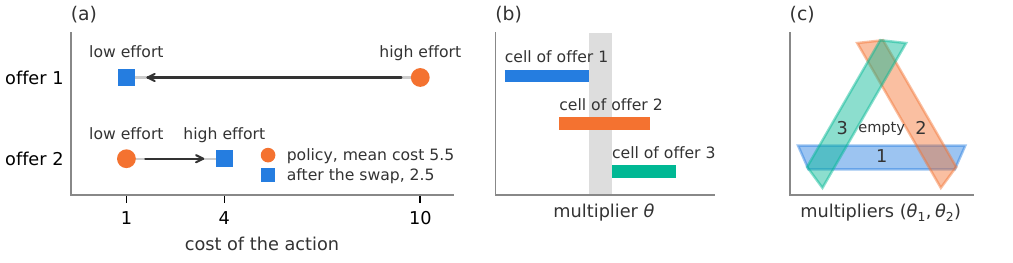}
\caption{(a) A saving at fixed quality. The offers 1 and 2 of two providers are equally likely. Swapping the two choices of the policy keeps the frequency of each action, hence the mean accuracy, and lowers the mean cost. (b, c) Why \(t+1\) queries. A multiplier is an exchange rate between quality and cost, and the cell of an offer contains the multipliers at which the choice of the policy there is best. The policy is optimal exactly when all cells meet. (b) With one quality score, cells are intervals. If they do not all meet, two of them are disjoint, and these two offers show a saving. (c) With two quality measures, every two of the three cells can meet while all three do not. At such a policy every wrapper with two queries that keeps quality saves exactly zero.}
\label{fig:cells}
\end{figure*}

Two providers are enough for such a saving (Figure~\ref{fig:cells}a). Both are equally likely to serve a request. Low effort costs 1 at both, and high effort costs 10 at the first and 4 at the second. The router uses high effort at the first provider and low effort at the second. Swapping the two choices keeps the accuracy and lowers the mean cost from \(5.5\) to \(2.5\).

The saving is hard to find because the policy is often a black box: a router behind an endpoint, a language model that is asked for its choice, or the scheduler of a vendor. Existing work designs better policies \citep{chen2023,ong2025,mei2025,he2026}, which does not help when the policy belongs to someone else or must stay in charge of quality. If all choices of the policy were known, a linear program would find the cheapest way to match actions to prices. But each choice at another price costs a call, and a swap based on too few of them can lose quality.

We therefore ask what a \emph{wrapper} around the policy can achieve with a few calls, for example in the gateway that forwards the requests. The wrapper sees the current prices of all actions, which we call the \emph{offer}. With one \emph{query}, that is one call of the policy, the wrapper learns the action probabilities of the policy for the same request at the current offer or at another one. In the example one query reveals no saving, because neither provider alone has a cheaper choice with the same accuracy. Two queries reveal the swap. In general:
\begin{center}
\emph{How many queries does a wrapper need to guarantee\\ a saving for every policy while quality is kept?}
\end{center}

\paragraph{What must be kept.}
The answer depends on how much must be kept, and one number \(t\) measures it. Each action has a vector of known quality measures, its \emph{features}, such as accuracy and delay, and the wrapper must keep their means or not lower them. Then \(t\) is the number of independent features, one for a single accuracy score. If the quality of the actions is unknown, the frequency of every action must be kept, and \(t\) is one less than the number of actions. Quality is kept \emph{for each request} separately, since requests may come from different users or carry separate quality agreements.

\paragraph{Key idea.}
The answer is a number that never exceeds \(t+1\), and the reason is geometric (Figure~\ref{fig:cells}b,c). Let a \emph{multiplier} price the features in units of cost. For each offer, the multipliers at which the choice of the policy is best form a convex set, the \emph{cell} of the offer. The policy is optimal exactly when all cells have a common point. In \(t\) dimensions, convex sets all meet if every \(t+1\) of them do. So a policy that leaves a saving reveals it at some \(t+1\) offers.

It is harder to show that fewer queries fail. With too few queries there are policies that leave a saving, yet no wrapper that keeps quality saves anything there. This holds even if it chooses its queries adaptively, randomizes, and acts differently at each offer. We write the saving of a wrapper with \(k\) queries as a sum of functions that each depend on the policy at only \(k\) offers. The sum is zero whenever all cells meet. Convexity then lets us replace functions of \(k\) offers by functions of \(k-1\) offers, until nothing is left.

\paragraph{Contributions.}
\begin{itemize}
\item \emph{An exact threshold} \(L\le t+1\) for the number of queries, for any number of offers and actions. With fewer than \(L\) queries, every wrapper that keeps quality saves exactly zero at some policies that leave a saving (Theorem~\ref{thm:threshold}).
\item \emph{The best guaranteed fraction.} With \(m\) offers, a simple wrapper with \(k\ge t+1\) queries guarantees the fraction \(\binom{k-1}{t}/\binom{m-1}{t}\) of the attainable saving on every instance, and no wrapper guarantees more on all of them (Theorem~\ref{thm:universal}). For one score the fraction is \({(k-1)/(m-1)}\). It falls with \(m\) only because the guarantee also holds at policies that leave little to save: the number of queries that recovers a fixed fraction of a given saving does not grow with the number of offers (Section~\ref{sec:conseq}). At each policy, the simple wrapper saves at least a constant fraction of what any wrapper saves that uses \(k\) queries and keeps quality, and the constant depends only on \(k\), \(m\), and the number of actions.
\item \emph{Past runs replace queries.} At independent prices, reassigning the logged actions of a recurring request keeps quality at every run, and no rule that keeps it exactly saves more from the same log (Theorem~\ref{thm:pool}). For any price sequence, a multiplier rule, which raises the price of quality after losing some of it, lets the total of a score fall by at most order \(\sqrt T\) over \(T\) runs (Theorem~\ref{thm:sequence}).
\item \emph{Evidence.} Savings are in percent of the router's fee, the cost of its own choices. At equal measured accuracy, the second query adds \(1.5\) to \(9.0\) points to the saving of the first, for each of six routers that give action probabilities. For hourly cloud jobs, reassignment lengthens the run time of a month by up to \(56\%\), and the multiplier rule by at most \(3.5\%\). The multiplier rule saves \(3.8\) and \(8.9\%\) in the median for two policies and costs \(0.2\) and \(0.4\%\) more for two that already look for low prices (Section~\ref{sec:menus}).
\end{itemize}

\paragraph{Quality on average.}
Keeping quality for each request costs part of the saving. If quality is kept only on average over many requests, a rule that sees the prices and never asks the policy is enough, unless the policy knows which requests gain more quality per unit of cost. For our six routers this rule saves \(10\) to \(51\%\), more than querying every offer for each request. For routers that have seen an earlier run of each problem and count its tokens, querying every offer saves more than this rule at two of three weights on cost, by \(6.5\) and \(25.3\) points (Sections~\ref{sec:conseq} and~\ref{sec:menus}).

\section{Related work}\label{sec:related}

\paragraph{Routing at fixed quality.}
Routers and cascades for language models trade cost against quality \citep{chen2023,ong2025}, often through a multiplier on a quality constraint \citep{mei2025,bhatti2026,he2026}. These works design the policy. We take the policy as given and ask what a few calls can guarantee.

\paragraph{Black-box access.}
Reductions in mechanism design also call an algorithm as a black box. They reassign outcomes by matching \citep{hartline2011match,dhrk17} or must keep an allocation rule monotone \citep{glt19,glt20}. The constraint there is an incentive, and here it is the quality of an unknown policy.

\paragraph{Counting constraints.}
With \(t\) constraints, a decision problem needs at most \(t\) extra randomizations \citep{ross1989}. The same count gives our upper bound. The lower bound, which makes \(L\) an exact query threshold, needs a new argument. If the frequency of every action must be kept, optimality is finite cyclic monotonicity \citep{rochet1987}, and \citet{kl2021} identify valuations for which two-cycles suffice. We show that this is so when an offer posts one unit price, such as a token price, and that cycles of any length can be needed when it posts two, such as one for input and one for output tokens.

\paragraph{Learning from past requests.}
Online allocation controls long-term constraints without knowing the input law, by dual updates \citep{neely2010,mahdavi2012,balseiro2023} or by solving a program over all requests so far \citep{kesselheim2018}. The multiplier rule and the reassignment rule belong to these two families. Here the constraint is set by the unknown policy, the benchmark is the saving that this policy leaves, and reassignment keeps quality at every run. Appendix~\ref{app:related} gives further comparisons.

\section{Problem}\label{sec:model}

We fix one request, such as one problem sent to a router. This section says what a wrapper may do, what it must keep, and what it can save.

\paragraph{Policy and wrapper.}
There are \(m\) offers \(i\in[m]=\{1,\ldots,m\}\) and \(d\) actions \(j\in[d]\). Action \(j\) costs \(C_{ij}\) at offer \(i\), and the cost matrix \(C\in\R^{m\times d}\) is known. The current offer \(I\) is random. Its distribution \(r\), the \emph{offer law}, is known and positive. The policy \(P\) is unknown. At offer \(i\) it takes action \(j\) with probability \(P_{ij}\), so its rows \(P_i\) lie in the simplex \(\Delta_d\), and its joint law of offer and action is \(\mu^0_{ij}=r_iP_{ij}\).

A \emph{wrapper} observes \(I\), queries rows of its choice, which may include \(I\), and emits one action. The wrapper may randomize, and each query may depend on earlier answers. Under the \emph{probability oracle} one query reveals \(P_i\) exactly. Under the \emph{sampling oracle} it returns a fresh independent action from \(P_i\). A \emph{run} serves the request once. A \emph{cap} limits the number of queries in every run, and we say so where only the average number is limited. Querying does not execute an action, and \(C\) excludes the cost of queries. A new request brings a new policy \(P\), so answers bought for one request do not reveal the rows of another. Section~\ref{sec:pool} treats many requests jointly.

\paragraph{What must be kept.}
Each action \(j\) has a known vector \(b_j\in\R^F\) of \(F\) features, such as its accuracy score or its delay. A closed polyhedral convex cone \(\mathcal K\subseteq\R^F\) contains the allowed changes. Let \(\mu_A(P)\) be the joint law of the offer and the action that the wrapper emits. A wrapper is \emph{valid} if for every policy \(P\)
\begin{equation}\label{eq:valid}
 \sum_{i,j}\bigl(\mu_A(P)-\mu^0\bigr)_{ij}b_j\in \mathcal K
 \quad\text{and}\quad
 \langle C,\mu_A(P)\rangle\le\langle C,\mu^0\rangle .
\end{equation}
So the mean features change only as allowed, and the mean cost does not rise. Three cases show the range.
\begin{itemize}
\item \emph{Known measures.} With \(\mathcal K=\{0\}\) every feature mean is kept, and with \(\mathcal K=\R^F_{\ge0}\) none may fall.
\item \emph{Uncertain quality.} Suppose the true quality vector \((v_j)_j\) of the actions is only known to be one of \(v^1,\ldots,v^F\) or a combination of them with nonnegative weights. Then \(b_j=(v^1_j,\ldots,v^F_j)\) and \(\mathcal K=\R^F_{\ge0}\) protect against all of them.
\item \emph{Unknown quality.} The features are the unit vectors \(b_j=e_j\) with \(\mathcal K=\{0\}\). Then the frequency of every action is kept, and so is the distribution of any outcome that depends only on the request and the action. We call this case \emph{fixed frequencies}.
\end{itemize}
Adding a constant to a feature changes nothing, so what counts are differences between actions. The number of independent features is
\[
 t=\dim W\le d-1,\qquad W=\operatorname{span}\{b_j-b_{j'}\}.
\]
Every feature change lies in \(W\), so we replace \(\mathcal K\) by \(\mathcal K\cap W\). We call the costs, the features, and the cone together an \emph{instance}.

\paragraph{Savings.}
For a set of offers \(U\) let \(G_U(P)\) be the largest cost reduction from replacing the rows \(P_i\), \(i\in U\), by other laws \(P'_i\) with \(\sum_{i\in U}r_i\sum_j(P'_{ij}-P_{ij})b_j\in \mathcal K\). The \emph{attainable saving} is \(G=G_{[m]}\), what a wrapper could save if it knew the whole policy. The saving of a wrapper is \(S_A(P)=\langle C,\mu^0-\mu_A(P)\rangle\), and every valid wrapper has \(0\le S_A\le G\). The wrapper \emph{guarantees the fraction} \(\gamma\) if \(S_A(P)\ge\gamma G(P)\) for every policy \(P\). The costs of a request need to be known only up to a factor, such as its unknown length, because multiplying all costs by one factor changes no valid wrapper and scales \(S_A\) and \(G\) alike.

\section{How many queries are needed}\label{sec:probability}

A wrapper finds a saving within the offers that it has seen. We say that a set \(U\) of offers \emph{shows a saving} at \(P\) if \(G_U(P)>0\). So the question is how many offers must be seen together before they show a saving. At the worst policy this number is
\begin{equation}\label{eq:L}
 L=\max_{P:\,G(P)>0}\ \min\{|U|:G_U(P)>0\}.
\end{equation}
Whether \(G_U(P)\) is zero depends only on which actions \(P\) uses at the offers of \(U\), so \(L\) does not depend on the law \(r\). The first theorem says that \(L\) is exactly the number of queries needed, and that it never exceeds \(t+1\). Sections~\ref{sec:subset} and~\ref{sec:lower} explain the two bounds, Section~\ref{sec:freq} treats unknown quality, and Section~\ref{sec:weaker} relaxes the requirements.

\begin{theorem}[Threshold at fixed quality]\label{thm:threshold}
Suppose \(G(P)>0\) for some policy, and let \(1\le k\le m\).
\begin{enumerate}
\item[(a)] \(1\le L\le\min(m,t+1)\).
\item[(b)] Under the probability oracle, some valid wrapper with a cap of \(k\) queries guarantees a positive fraction if and only if \(k\ge L\).
\item[(c)] At every policy \(P\), every valid wrapper with cap \(k\) saves at most
\[
 c\,\max_{|U|=k}G_U(P),
\]
where \(c\) depends only on \(m\), \(k\), and \(d\). So it saves exactly zero if no \(k\) offers show a saving at \(P\).
\end{enumerate}
\end{theorem}

The bound \(t+1\) does not depend on the number of offers or actions. If only a mean score must be kept, two queries suffice on every instance, and each further quality measure can add one. The bound is attained for all \(t\ge1\) and \(m\ge2\): Proposition~\ref{prop:prices} gives instances with fixed frequencies, where \(t=d-1\), at which \(L=\min(m,t+1)\).

Part (c) says that a wrapper cannot save what its queries cannot see. If a saving at a policy shows only when more than \(k\) offers are seen together, the wrapper saves exactly zero there. If no \(k\) offers show more than a little, it saves little. The constant does not depend on the costs, the features, or the offer law. The statement covers randomized adaptive wrappers and wrappers that use a different rule at each offer.

\paragraph{An example where two queries fail.}
Take three offers and three actions on a ring, and let the frequency of every action be kept, so \(t=2\). At offer \(i\) action \(i\) costs one, the next action on the ring costs zero, and the remaining one costs ten. The policy takes action \(i\) at offer \(i\). Every swap between two offers raises the cost, and only a rotation of all three saves. By part (c), every valid wrapper with two queries saves exactly zero at this policy.

\subsection{Why \texorpdfstring{\(t+1\)}{t+1} queries suffice, and what they save}\label{sec:subset}

The upper bound is a dimension count. A saving at \(P\) is a set of weights \(x_{ijj'}\ge0\) on replacements of an action \(j\) used at offer \(i\) by an action \(j'\), with \(\sum x_{ijj'}(b_{j'}-b_j)\in \mathcal K\) and \(\sum x_{ijj'}(C_{ij'}-C_{ij})<0\). So the point \((0,-1)\) lies in the convex cone generated by the vectors \((b_{j'}-b_j,\,C_{ij'}-C_{ij})\) and by \((-\kappa,0)\) with \(\kappa\in \mathcal K\). These vectors span at most \(t+1\) dimensions. By Carath\'eodory's theorem \(t+1\) of them suffice, and they involve at most \(t+1\) offers. This count proves (a).

To turn a visible saving into a guarantee, let a wrapper at the current offer \(i\) query a uniform \(k\)-subset \(U\) that contains \(i\) and apply the cheapest allowed reassignment within \(U\). We call it the \emph{subset wrapper}. Every subset contributes an allowed change, so the wrapper is valid, and it saves
\begin{equation}\label{eq:subset}
 S(P)=\binom{m-1}{k-1}^{-1}\sum_{|U|=k}G_U(P).
\end{equation}
How much of the attainable saving is this? Every saving is made of parts that involve at most \(t+1\) offers. Counting the \(k\)-subsets that contain these offers gives a fraction that holds for every instance. The next theorem says that no valid wrapper guarantees more on all instances, and that none saves much more even at a single policy.

\begin{theorem}[Best guaranteed fraction]\label{thm:universal}
Let \(1\le t<m\) and \(1\le k\le m\).
\begin{enumerate}
\item[(a)] If \(k\ge t+1\), the subset wrapper guarantees the fraction
\[
 \binom{k-1}{t}\Big/\binom{m-1}{t}
\]
for all costs, features with \(t\) independent directions, cones \(\mathcal K\), and offer laws.
\item[(b)] For all \(t\) and \(m\) there is an instance on which, for every \(k\), no valid wrapper with cap \(k\) guarantees more than this fraction.
\item[(c)] At every policy \(P\), every valid wrapper with cap \(k\) saves at most \(c\binom{m-1}{k-1}S(P)\), with the constant \(c=c(m,k,d)\) of Theorem~\ref{thm:threshold}(c).
\end{enumerate}
\end{theorem}

So the subset wrapper gives the best guarantee that holds on every instance, for every number of queries, offers, and quality measures. By (c) it is also optimal at each policy, up to a factor that depends only on \(m\), \(k\), and \(d\). Part (c) follows from Theorem~\ref{thm:threshold}(c), because the sum in \eqref{eq:subset} is at least its largest term.

The fraction is the chance to find \(t\) hidden offers. In the instance that proves (b), a saving needs one offer that the wrapper knows in advance and \(t\) others, which look like the rest until they are queried. One query must go to the known offer. The other \(k-1\) queries find the \(t\) hidden offers among \(m-1\) with probability at most \(\binom{k-1}{t}/\binom{m-1}{t}\). For one score this is \((k-1)/(m-1)\): the first query guarantees nothing, and each further one adds \(1/(m-1)\).

The fraction falls with \(m\) only because the guarantee also holds at policies that leave little to save: in that instance the attainable saving is itself of order \(1/m\). The number of queries that recovers a fixed fraction of a given saving does not grow with the number of offers (Section~\ref{sec:conseq}).

The guarantee in (a) starts at \(k=t+1\). If \(L\le k\le t\), a positive fraction is still guaranteed, but it depends on the instance and the offer law (Appendix~\ref{app:threshold}).

\subsection{Why fewer queries save nothing}\label{sec:lower}

It remains to prove part (c) of Theorem~\ref{thm:threshold}: what a wrapper with \(k\) queries cannot see, it cannot save, even if it randomizes and chooses its queries adaptively. The argument has three steps. First, the saving of the wrapper is a sum of functions of \(k\) rows. Second, this sum lies between zero and the attainable saving, so it vanishes at every optimal policy. Third, such a sum is small at every policy that looks nearly optimal to \(k\) queries.

\paragraph{The saving is a sum of functions of \(k\) rows.}
Fix a valid wrapper with cap \(k\) and a policy \(P\). Give every row \(i\) a finite list of possible entries, which we call \emph{labels}: the \(d\) single actions and the law \(P_i\). A label \(x\) has a mean cost \(c_i(x)\) and a mean feature vector \(b(x)\). Let \(g\) stand for any policy whose rows are labels, for example \(P\) itself. On these policies the saving \(H=S_A\) is a sum of functions that each depend on at most \(k\) rows. The reason is that the wrapper sees at most \(k\) labels before it acts \citep{buhrman2002}. We say that \(H\) has \emph{order} at most \(k\). Validity forces \(0\le H\le G\) at every such policy. We show that these two properties give \(H(P)\le c\max_{|U|=k}G_U(P)\), which is part (c).

\begin{figure}[t]
\centering
\includegraphics[width=\linewidth]{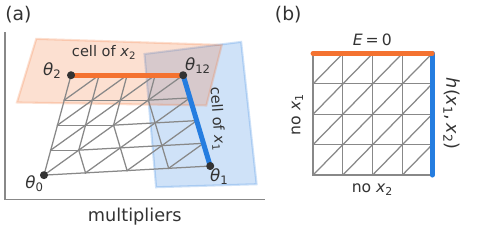}
\caption{Lemma~\ref{lem:peel} for \(k=2\): a function \(h(x_1,x_2)\) of two labels becomes a sum of functions of one label. (a) A square is cut into triangles and mapped into the multipliers. One side lies in the cell of \(x_1\) and one in the cell of \(x_2\). The corners \(\theta_1\), \(\theta_2\), and \(\theta_{12}\) lie in the cells of the labels that their indices name, and \(\theta_0\) is arbitrary. (b) Each edge from \(v\) to \(w\) carries the term \(E=h(y_1(v),y_2(w))-h(y_1(v),y_2(v))\). Here \(y_i(u)\) is \(x_i\) on the side in the cell of \(x_i\), and elsewhere a best action of row \(i\) at the point \(u\). With signs, the terms on the edges of a triangle add up to its mixed difference, which is zero. Inner edges cancel, so the terms on the four sides add up to zero. The side in the cell of \(x_1\) contributes \(h(x_1,x_2)\) minus a function of \(x_1\). The side in the cell of \(x_2\) contributes zero, and the other two sides contribute functions that do not depend on \(x_1\) or on \(x_2\).}
\label{fig:peel}
\end{figure}

\paragraph{Optimal policies are those whose cells meet.}
Let \(\Theta=\{\theta\in W:\langle\theta,\kappa\rangle\ge0\ \forall\kappa\in \mathcal K\}\) be the set of multipliers for the feature constraints. At \(\theta\in\Theta\) the label \(x\) of row \(i\) \emph{wastes}
\begin{equation}\label{eq:waste}
 \phi_\theta(i,x)=c_i(x)-\langle\theta,b(x)\rangle-\min_j\bigl(C_{ij}-\langle\theta,b_j\rangle\bigr)\ge0 .
\end{equation}
The \emph{cell} \(A_i(x)\) is the set of all \(\theta\in\Theta\) at which \(x\) wastes nothing. It is closed and convex, and the cells of each row cover \(\Theta\). By linear programming duality,
\begin{equation}\label{eq:dual}
 G_U(g)=\min_{\theta\in\Theta}\sum_{i\in U}r_i\,\phi_\theta(i,g_i).
\end{equation}
So \(G_U(g)=0\) exactly when the cells \(A_i(g_i)\), \(i\in U\), have a common point (Figure~\ref{fig:cells}). In this picture Theorem~\ref{thm:threshold}(a), proved above by counting, is Helly's theorem: convex sets in \(t\) dimensions all meet if every \(t+1\) of them do.

\paragraph{Peeling.}
The next lemma closes the gap between ``every \(k\) cells meet'' and ``all cells meet'' for functions of this kind. With \(H=S_A\) and \(g=P\) it proves part (c).

\begin{lemma}[Peeling]\label{lem:peel}
Let \(k\le m\), and let \(H\) have order at most \(k\) and satisfy \(|H|\le G\) at all policies whose rows are labels. Then \(|H(g)|\le c\max_{|U|=k}G_U(g)\) at every such policy \(g\), where \(c\) depends only on \(m\), \(k\), and \(d\).
\end{lemma}

\emph{Idea.} We lower the order of \(H\) step by step. Take \(k=2\) and one term \(h(x_1,x_2)\) of \(H\), a function of two labels. If its mixed difference \(h(x_1,x_2)-h(x_1',x_2)-h(x_1,x_2')+h(x_1',x_2')\) is zero for all labels, then \(h\) is a sum of a function of \(x_1\) and a function of \(x_2\). What we know is that the difference is zero if the cells of the four labels share a multiplier. To see this, let all other rows take a best action at this multiplier. Then \(G=0\), and hence \(H=0\), at the four policies. In the mixed difference of \(H\) every term other than \(h\) cancels, because it ignores \(x_1\) or \(x_2\).

Suppose the cells of \(x_1\) and \(x_2\) meet. Since cells are convex, a square can be mapped into the multipliers with one side in the cell of \(x_1\) and the next side in the cell of \(x_2\) (Figure~\ref{fig:peel}). Every point of the square gets a label for each of the two rows: \(x_i\) on the side in the cell of \(x_i\), and elsewhere an action that is best at the multiplier of the point. We cut the square into triangles such that the cells of all labels at the corners of a triangle share a multiplier. Then the mixed difference of these labels is zero for each triangle. We add these differences up. Everything cancels except on the sides of the square, and there every term but \(h(x_1,x_2)\) depends on one label only. So functions of one label can replace \(h\).

For any \(k\) the square becomes a cube with one corner for each subset \(S\) of the \(k\) rows. The corner is mapped to a common point of the cells of the labels \(x_i\), \(i\in S\). The cube is cut into simplices such that the cells of all labels at the corners of one simplex share a multiplier. Then the \(k\)-fold difference of \(h\) is zero on every simplex. The sum over all simplices reduces to \(h(x_1,\ldots,x_k)\) plus terms that each ignore one of the labels. So a sum of functions of \(k\) labels becomes a sum of functions of \(k-1\) labels. Repeating this leaves a constant, which is zero.

If the cells of \(x_1,\ldots,x_k\) do not meet, the corner for \(S\) is mapped to the multiplier at which the labels \(x_i\), \(i\in S\), waste least. Waste is convex in the multiplier, so at every point of the cube the labels \(x_i\) that occur there waste at most \(G_U\), where \(U\) is the set of the \(k\) rows. Each simplex then adds an error of at most \(2^kG_U\). The cube has to be cut only where the best action of a row changes, so the number of simplices is bounded in terms of \(k\) and \(d\) alone (Appendix~\ref{app:threshold}).

\subsection{Fixed frequencies}\label{sec:freq}

If nothing is known about quality, every action frequency must be kept. Then \(t=d-1\), and Theorem~\ref{thm:threshold} allows a threshold as large as the number of actions. The bound is reached as soon as an offer posts two unit prices, such as one for input and one for output tokens. It is not reached with a single one.

Savings now come from cycles. A cycle uses distinct rows \(i_1,\ldots,i_\ell\) with distinct actions \(a_h=f(i_h)\) of a deterministic policy \(f\) and gives row \(i_h\) the action \(a_{h+1}\), with \(a_{\ell+1}=a_1\). The cycle improves \(f\) if its saving \(\sum_h(C_{i_ha_h}-C_{i_ha_{h+1}})\) is positive. A policy is optimal exactly when it supports no improving cycle, which is finite cyclic monotonicity \citep{rochet1987}.

\begin{corollary}[Fixed frequencies]\label{cor:freq}
For \(b_j=e_j\) and \(\mathcal K=\{0\}\), \(L\) equals \(L(C)\), the length of the shortest improving cycle, maximized over suboptimal deterministic policies. Let \(\bar L(C)=\max_{R\subseteq[m]}L(C_R)\), where \(C_R\) has the rows of \(R\). With a cap of \(k\) queries, one fraction \(\gamma>0\) can be guaranteed for all positive offer laws if and only if \(k\ge\bar L(C)\).
\end{corollary}

So \(L\) queries are enough for a given offer law, and \(\bar L\) are needed if the guaranteed fraction should not depend on how rare some offers are. Appendix~\ref{app:frequencies} gives explicit fractions and shows how a guarantee between \(L\) and \(\bar L\) degrades as offers become rare.

The number of unit prices in an offer decides whether \(L\) can grow with the number of actions. Suppose offer \(i\) posts a vector \(s_i\) of unit prices, one for each resource, and action \(j\) consumes the amounts \(u_j\), so \(C_{ij}=\langle s_i,u_j\rangle\).

\begin{proposition}[One price or two]\label{prop:prices}
For fixed frequencies and one resource, \(\bar L(C)\le2\). With two resources there are, for all \(m,d\ge2\), positive prices and positive resource uses with \(L(C)=\bar L(C)=\min(m,d)\).
\end{proposition}

With one resource, an assignment without an improving swap is sorted, hence optimal. With two, resource and price vectors on slightly rotated regular polygons make every shorter cycle lose and the full rotation gain \citep{bauschke2007}. 

So it pays to know which quality measures matter: this replaces a threshold that can grow with the number of actions by one of at most \(t+1\).

\subsection{Weaker requirements}\label{sec:weaker}

The threshold does not disappear if the requirements are relaxed a little. A wrapper that exceeds a cap \(k<L\) with probability \(q\), or violates the constraint by \(\varepsilon\) in total variation, guarantees at most a fraction of order \(\varepsilon+q\). If features are kept exactly and only the average number of queries is limited, the best fraction is proportional to the average number beyond the first, up to constants of the instance and the offer law (Appendix~\ref{app:stable}). If a query returns one sampled action instead of the probabilities and all frequencies are kept exactly, no cap on the number of samples allows a guaranteed fraction, but a bounded number of samples on average does (Appendix~\ref{app:race}).

\section{Past runs replace queries}\label{sec:pool}

So far the wrapper pays for \emph{hypothetical} queries, that is queries at offers other than the current one, and it knows the offer law. Past runs remove both needs. From here on we also call a wrapper a \emph{rule}, whether it uses queries, past runs, or only the price. Section~\ref{sec:runs} treats independent runs. The same result bounds the number of queries when there are many offers, and it shows what remains to be gained if quality is kept only on average (Section~\ref{sec:conseq}). Section~\ref{sec:seq} treats any sequence of prices.

\subsection{Independent runs}\label{sec:runs}

\paragraph{Without observations the offer law must be known.}
Suppose a wrapper knows nothing about \(r\) and is valid for every \(r\). Its output at offer \(i\) does not depend on \(r\). Letting \(r\) concentrate on \(i\) shows that the features must be kept at each offer separately. So it saves at most what one query at the current offer saves, for any number of queries.

\paragraph{The reassignment rule.}
Past observations can take the place of the offer law. An observation \(O_s=(I_s,p_s)\) is an offer together with what the policy did there. Either \(p_s\) is the whole action law, or it is only the action that the policy chose, written as a unit vector. Of \(n\) observations \(O_1,\ldots,O_n\) the last belongs to the current run. The \emph{reassignment rule} replaces the \(n\) observed laws, each with weight \(1/n\), by the cheapest ones whose total feature change lies in \(\mathcal K\), and acts by the replacement of the current one.

The observations must be exchangeable, for example independent draws from an unknown law. This covers three settings.
\begin{itemize}
\item \emph{A recurring request.} The observations are the logged runs of one request, and its own features are kept.
\item \emph{A stream or a batch of different requests.} Each request is handled once, at its own offer, and the features are kept on average over requests.
\item \emph{One request and past offers.} The policy is queried at the current offer and at \(n-1\) past ones, and the features of this request are kept.
\end{itemize}
In the first two there are no hypothetical queries.

The rule keeps the features for a simple reason. The solution depends only on the unordered observations, and equal observations get equal replacements. Given the unordered observations, the current one is equally likely to be any of them. So the mean change at the current run is the average change over all \(n\), which is allowed.

\paragraph{How fast it learns.}
The saving approaches the best possible one at the rate \(1/\sqrt n\), up to a logarithm. Let \(\bar G\) be the largest saving when the law of the observations is known, and let \(S_n\) be the mean saving of the rule at run \(n\). Theorem~\ref{thm:pool}(b) says that \(\bar G-S_n\) is at most of the order of \(\sqrt{tB\bar G/n}\), where \(B\) bounds what the policy can waste in one run. The waste of an observation \((i,p)\) at a multiplier \(\theta\) is \(\phi_\theta(i,p)\) from \eqref{eq:waste}, the loss of the law \(p\) at offer \(i\) when the features are priced at \(\theta\).

The constant \(B\) depends only on the instance. Let \(\omega<\infty\) be the largest cost difference between two actions at one offer, \(D=\max_{j,j'}|b_j-b_{j'}|\), and let \(\kappa_1,\ldots,\kappa_{n_{\mathcal K}}\) generate \(\mathcal K\). Consider the points \(\theta\in W\) that are determined by \(t\) equations, each of the form \(\langle\theta,b_j-b_{j'}\rangle=\alpha\) with \(|\alpha|\le1\) or \(\langle\theta,\kappa_l\rangle=0\), and let \(\varrho\) be their largest norm. For one score, \(\varrho\) is one over the smallest gap between different scores. Then \(B=\omega(1+\varrho D)\) bounds the waste of one run at the multipliers that price a cheapest reassignment.

\begin{theorem}[Observations replace the offer law]\label{thm:pool}
Let \(O_1,O_2,\ldots\) be independent draws from an unknown law, possibly on infinitely many offers, and use the reassignment rule at every run \(n\) with the observations up to \(n\).
\begin{enumerate}
\item[(a)] At every run the feature change, averaged over the observations and the choice of the action, lies in \(\mathcal K\), and the mean cost does not rise. For \(\mathcal K=\{0\}\), with probability at least \(1-\delta\), the total of feature \(\ell\) over \(T\) runs differs from that of the policy by at most
\[
 \bigl(\max_jb_j^\ell-\min_jb_j^\ell\bigr)\sqrt{2T\log(2/\delta)} .
\]
For \(\mathcal K=\R^F_{\ge0}\) this bounds how much it can fall.
\item[(b)] \(S_n\) never decreases, it is positive for \(n\ge t+1\) if \(\bar G>0\), and for every \(n\)
\[
 0\le\bar G-S_n\le 3\sqrt{\frac{t\,B\,\bar G\,\log(nd^2+n_{\mathcal K})}{n}} .
\]
\item[(c)] A rule whose mean feature change at run \(n\) lies in \(\mathcal K\) for all exchangeable \(O_1,\ldots,O_n\), including a fixed list in random order, saves at most \(S_n\) at that run. If \(\mathcal K=\{0\}\), it is enough that this holds for independent draws from every law.
\item[(d)] For every \(\beta\ge4\) there are an instance with one score, two actions, and three offers, and a law with \(B=\beta\bar G\), at which \(S_n\le2(n-1)\bar G/\beta\) for all \(n\) and \(\bar G-S_n\ge\frac14\sqrt{B\bar G/n}\) for \(n\ge\beta/4\).
\end{enumerate}
\end{theorem}

So quality is kept at every run (a), the saving approaches the best possible one at a known rate (b), no rule with the same guarantee saves more from the same observations (c), and the rate cannot be improved in general (d).

Appendix~\ref{app:runs} gives the proof, and the idea is as follows. For (a), order the runs backwards. Given the unordered first \(n\) observations and everything after them, the change at run \(n\) has an allowed mean, so the total is a martingale in reversed time. For (b), the multiplier that prices the cheapest reassignment is determined by at most \(t\) of the \(n\) observations. At any multiplier the policy wastes at least \(\bar G\) per run on average, so the other observations show a waste close to \(\bar G\) or more. A union bound then runs over the choices of \(t\) observations, and not over the offers. For (c), average the rule over all orderings of a fixed set of observations. The result is a reassignment within this set and cannot beat the cheapest one.

\paragraph{A run is worth a query.}
If no \(n\) offers show a saving, no valid rule saves anything in the first \(n\) runs of a recurring request. A wrapper that knows \(r\) can simulate \(n\) runs with \(n\) queries, and by Theorem~\ref{thm:threshold}(c) it saves exactly zero. By run \(t+1\) every policy with \(\bar G>0\) has a positive saving. How much is saved depends on the ratio \(B/\bar G\) of the largest waste of one run to the attainable saving. Up to the factor \(t\) and a logarithm, a constant fraction of \(\bar G\) is saved after \(B/\bar G\) runs, and by (d) not earlier.

\subsection{Many offers, and quality on average}\label{sec:conseq}

\paragraph{Many offers need not mean many queries.}
How many queries does a one-off request need for a saving of a given size when \(r\) is known? Query the current offer and \(k-1\) independent draws from \(r\), and use the reassignment rule on these \(k\) observations. This is the setting of Theorem~\ref{thm:pool} with \(n=k\) and \(\bar G=G(P)\). By its part (b), the fraction \(\gamma<1\) of \(G(P)\) is saved at every policy \(P\) for which
\[
 k\ \ge\ \frac{9\,t\,B\,\log(kd^2+n_{\mathcal K})}{(1-\gamma)^2\,G(P)} ,
\]
whatever the number of offers. Fewer queries are not enough in general. At the policies that prove Theorem~\ref{thm:universal}(b), \(B/G\) is \(m\) times a constant that depends only on \(t\), and a guarantee of the fraction \(\gamma\) there needs \(k\ge1+\gamma^{1/t}(m-1)\) queries. So for every \(t\), the number of queries that recovers a fixed fraction of a saving \(G\) on every instance is of order \(B/G\), up to a logarithm.

\paragraph{A stream needs only the price.}
If features are kept only on average over many different requests, the policy is hardly needed. As \(n\to\infty\), the reassignment rule for a stream responds with \(\arg\min_j\,(C_{ij}-\langle\theta^\star,b_j\rangle)\) for a fixed \(\theta^\star\), with ties randomized to meet the feature constraint. We call this \emph{choosing by price} (``price only'' in the tables), since the rule sees only the offer. The policy matters only through its mean features, and whatever else it knows about the request is discarded. Appendix~\ref{app:answer} characterizes when the policy's answer to a single request improves on this rule: it must predict which requests gain more quality per unit of cost. Knowing how hard a problem is does not suffice, because harder problems gain more from effort but effort on them also costs more. So queries matter when quality is kept for each request, or when the policy knows both the gain and the fee of a request. Section~\ref{sec:menus} measures what the stronger guarantee costs and tests both kinds of routers.

\subsection{Any price sequence}\label{sec:seq}

Real prices depend on the past, and then the current run is no longer exchangeable with earlier ones. A rule that keeps track of the quality it has lost so far, and corrects it, does not need exchangeability. Let the runs \(s=1,2,\ldots\) have arbitrary offers \(I_s\) and policy laws or actions \(p_s\). The \emph{multiplier rule} keeps a multiplier \(\theta_s\in\Theta\), emits an action \(a_s\) that minimizes \(C_{I_sj}-\langle\theta_s,b_j\rangle\), and sets
\[
 \theta_{s+1}=\Pi_\Theta(\theta_s+\eta g_s),\qquad g_s=\sum_jp_{sj}b_j-b_{a_s},
\]
where \(\Pi_\Theta\) is the projection onto \(\Theta\). The update raises the price of a feature after losing some of this feature. This is online dual descent \citep{neely2010,mahdavi2012,balseiro2023}.

The error in quality depends on how much a unit of quality can cost. Let \(\bar\theta\) be the largest ratio \(|C_{ij}-C_{ij'}|/|b_j-b_{j'}|\) over the offers seen and pairs with \(b_j\ne b_{j'}\). For one score it is the highest cost of a unit of quality that occurs. The waste \(\phi_\theta\) is that of \eqref{eq:waste}.

\begin{theorem}[Any price sequence]\label{thm:sequence}
Let \(\theta_1\in\Theta\) and \(\eta>0\).
\begin{enumerate}
\item[(a)] On every sequence and for every \(T\), the total feature change over \(T\) runs is within distance \(|\theta_{T+1}-\theta_1|/\eta\) of \(\mathcal K\), and \(|\theta_{T+1}|^2\le|\theta_1|^2+T(2\eta\omega+\eta^2D^2)\). For one score that must not fall, the total decreases by at most \(\pos{\bar\theta-\theta_1}/\eta+D\). For one score with \(\mathcal K=\{0\}\), it changes by at most \((\bar\theta+|\theta_1|)/\eta+D\).
\item[(b)] On every sequence the total saving is at least
\[
 \sum_{s=1}^T\phi_{\theta_s}(I_s,p_s)-\frac{|\theta_1|^2}{2\eta}-\frac{\eta D^2T}2 .
\]
\item[(c)] Let \((I_s,p_s)\) be any random process and \(\tau\ge1\). Let \(G^\tau_s\) be the saving attainable at run \(s\) by a rule that knows the law of \((I_s,p_s)\) given all runs up to \(s-\tau\) and keeps the mean features under this law. The mean total saving is at least
\[
 \sum_{s=1}^T\E G^\tau_s-\frac{|\theta_1|^2}{2\eta}-\bigl(\tau-\tfrac12\bigr)\eta D^2T .
\]
\end{enumerate}
\end{theorem}

\begin{figure*}[t]
\centering
\includegraphics[width=\linewidth]{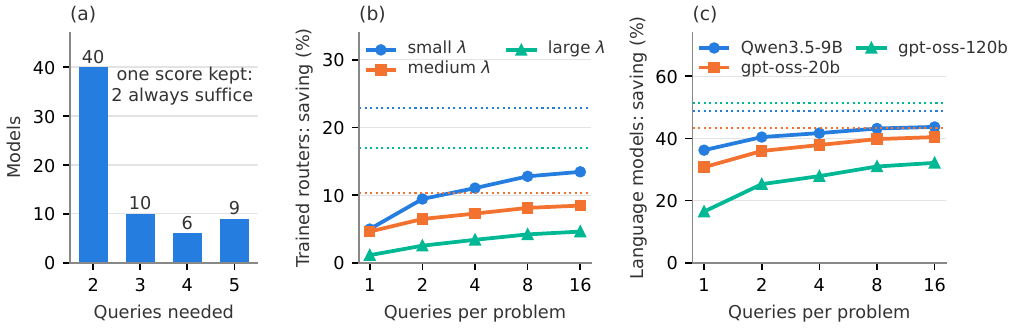}
\caption{How many queries help. (a) Queries needed on the price menus of 65 hosted language models when the frequency of every action is kept, for a guarantee that does not depend on offer frequencies (\(\bar L\)). (b, c) Saving of trained routers (b) and language models (c) on competition mathematics at equal measured accuracy, against the number of queries per problem. Each query returns the action probabilities. The first query is at the current price, the others are at past prices, and the offer law is unknown. After the first query, the second adds most. Dotted lines choose by price alone, the limit for a stream of problems. The scales of (b) and (c) differ.}
\label{fig:menus}
\end{figure*}

Part (a) bounds the change of quality, (b) the saving, and (c) compares the saving with a rule that knows how prices evolve. With \(\eta\) of order \(1/\sqrt T\), one score falls by at most order \(\sqrt T\) in total on every sequence, and the saving loses order \(\tau\sqrt T\). For several features \(\eta\) of order \(T^{-1/3}\) makes both errors of order \(T^{2/3}\) for fixed \(\tau\). With \(\theta_1\ge\bar\theta\) a score that must not fall is never more than \(D\) below that of the policy, at an initial cost of at most \(\theta_1^2/(2\eta)\). A natural choice of the lag \(\tau\) is the time after which the past no longer predicts the run. For independent runs it is \(\tau=1\), and \(G^\tau_s=\bar G\). 

The proof (Appendix~\ref{app:runs}) rests on one identity: the saving at run \(s\) is \(\phi_{\theta_s}(I_s,p_s)+\langle\theta_s,g_s\rangle\), and the second term is almost the increase of \(|\theta_s|^2/(2\eta)\).

\section{Experiments}\label{sec:menus}

The experiments with language model routers test Theorems~\ref{thm:threshold} and~\ref{thm:universal} at real prices. We ask how many queries the price lists of real models need, what the second query adds, whether past runs replace queries (Theorem~\ref{thm:pool}), what the guarantee for each request costs, and what changes when the router knows the problem. The experiments with cloud jobs, whose prices depend on the past, test the two rules for recurring runs (Theorems~\ref{thm:pool} and~\ref{thm:sequence}).

\begin{table*}[t]
\centering\small
\caption{Savings on 1,219 competition problems at equal measured accuracy, with a known offer law. The rules with queries keep the score of each problem, and ``price only'' sees no answer and keeps accuracy on average over problems. ``All 11'' queries every offer. Fee: \$ per 1,000 problems. Parentheses: saving net of the router calls after the first. Brackets: paired \(95\%\) bootstrap intervals over problems, bold if they are above zero.}
\label{tab:main}
\setlength{\tabcolsep}{6pt}\begin{tabular}{lrrrrrrr}\toprule
 & Fee & Accuracy & \multicolumn{5}{c}{Saving in \% of the fee}\\\cmidrule(lr){4-8}
Router & (\$/1,000) & (\%) & 1 query & 2 queries & second query adds & all 11 & price only\\\midrule
\multicolumn{8}{l}{\emph{A query returns the action probabilities}}\\
Trained, small $\lambda$ & 4.06 & 82.7 & 5.0 & 9.5 (9.4) & \textbf{4.5} [4.2, 4.8] & 13.9 (12.9) & 22.8\\
Trained, medium $\lambda$ & 2.18 & 77.9 & 4.6 & 6.5 (6.3) & \textbf{1.9} [1.6, 3.1] & 8.6 (6.9) & 10.3\\
Trained, large $\lambda$ & 1.03 & 64.8 & 1.1 & 2.6 (2.3) & \textbf{1.5} [1.4, 1.6] & 4.9 (1.1) & 17.0\\
Qwen3.5-9B & 3.39 & 76.4 & 36.2 & 40.5 (40.1) & \textbf{4.3} [3.7, 4.8] & 44.0 (40.6) & 48.7\\
gpt-oss-20b & 2.69 & 74.0 & 30.7 & 36.0 (35.8) & \textbf{5.3} [4.7, 5.9] & 40.8 (38.8) & 43.5\\
gpt-oss-120b & 3.36 & 75.2 & 16.5 & 25.5 (25.2) & \textbf{9.0} [8.5, 9.5] & 32.8 (30.0) & 51.4\\
\midrule
\multicolumn{8}{l}{\emph{A query returns the most likely action, which the router always takes}}\\
Trained, small $\lambda$ & 4.05 & 82.8 & 3.8 & 5.1 (5.0) & \textbf{1.3} [1.0, 1.9] & 6.9 (6.0) & 21.6\\
Trained, medium $\lambda$ & 2.05 & 77.7 & 2.2 & 3.3 (3.2) & \textbf{1.2} [0.7, 3.0] & 4.7 (2.8) & 6.5\\
Trained, large $\lambda$ & 1.00 & 65.1 & 0.0 & 0.0 ($-$0.4) & 0.0 [0.0, 0.0] & 0.3 ($-$3.5) & 13.5\\
Qwen3.5-9B & 3.62 & 79.9 & 2.4 & 7.0 (6.6) & \textbf{4.6} [3.9, 5.7] & 13.4 (10.2) & 34.3\\
gpt-oss-20b & 2.15 & 74.0 & 1.5 & 9.2 (9.0) & \textbf{7.7} [6.7, 9.6] & 18.0 (15.5) & 29.3\\
gpt-oss-120b & 3.23 & 74.5 & 3.5 & 13.2 (12.9) & \textbf{9.7} [8.6, 11.1] & 22.8 (19.9) & 51.3\\
\bottomrule\end{tabular}

\end{table*}

\subsection{Language model routers}

\paragraph{Setup.}
A public marketplace snapshot lists 65 open-weight models with at least three distinct pairs of input and output prices \citep{openrouter2026}. We call the price pairs of a model its \emph{menu}. The model that answers the problems, the \emph{served model}, is gpt-oss-20b. An offer is one of its eleven price pairs, all equally likely. An action is a reasoning effort, low, medium, or high, with or without eight worked examples. One of the six is left out because another one is at least as accurate and never costs more. Each of the other five has one score, its accuracy, so \(t=1\).

A request is one of 1,855 competition problems: AIME from 1983 to 2026, and problems with integer answers from HMMT and three other contests. We ran each action four times on every problem. The 636 AIME problems before 2016 are used for training, and savings and accuracies are measured on the other 1,219. High effort solves \(88\%\) of them, and low effort \(46\%\) at a twentieth of the cost. All rules plan with costs computed from the mean tokens on the training problems, and the fee of a run counts the tokens used on the problem itself.

The policy is one of six routers. Three are small networks trained on the 636 problems to maximize accuracy minus a multiple \(\lambda\) of the fee. Three are language models that read the problem, the actions, and their current costs. A router either gives the probabilities of its actions or commits to the most likely one, and a query returns the probabilities or the chosen action. Savings are in percent of the router's fee, and differences between savings are in points.

\paragraph{Comparison at equal accuracy.}
A score is only an estimate, so a rule can keep the mean score and still lose accuracy (Appendix~\ref{app:menus} bounds this loss). We therefore compare all rules at equal measured accuracy. The test problems are split into ten folds, and the score of an action on a problem is its accuracy on the other nine folds. Each rule keeps the router's mean score plus a margin. The margin is the same for all problems and is set so that the measured accuracy equals the router's. The margin can also be set beforehand: with scores and margin set on the 1,219 problems and applied once to 2,500 new ones from another collection, two queries change the accuracy of the six routers by \(-0.1\) to \(0.4\) points, and all six \(95\%\) intervals contain zero.

\paragraph{How many queries do real menus need?}
Many menus need more than two queries if all action frequencies must be kept. The threshold \(\bar L\) of Corollary~\ref{cor:freq} is three to five for 25 of the 65 menus, and for 24 of the 39 with five or more price pairs (Figure~\ref{fig:menus}a). The menu of gpt-oss-20b needs four queries. With a cap of two, every valid wrapper saves exactly zero on 305 of the \(5^{11}\) deterministic policies although each of them leaves a saving, up to \(2.8\%\) of the fee. At the spot prices of Section~\ref{sec:spot} the threshold is five to eight (Appendix~\ref{app:spot}).

\paragraph{What does the second query add?}
If the router gives probabilities, the second query adds \(1.5\) to \(9.0\) points to the saving of the first (Table~\ref{tab:main}). The score of each problem is kept, all paired \(95\%\) bootstrap intervals over problems exclude zero, and the query itself costs \(0.1\) to \(0.4\%\) of the fee. On the 2,500 new problems the gain is \(1.3\) to \(8.2\) points with the margin set there and \(1.3\) to \(8.6\) with the margin set beforehand. With gpt-oss-120b as the served model and its own 16 price pairs it is \(1.6\) to \(8.1\) points (Appendix~\ref{app:menus}).

Further queries add less than the second one (Figure~\ref{fig:menus}b,c). Here the offer law is unknown, and the wrapper asks at past prices instead of chosen ones. With two queries the saving is within \(0.2\) points of that with a known offer law, and with eight queries it is within \(2\) points of that with all eleven offers known.

\paragraph{Which routers leave a saving?}
Routers that price their choices well leave little. The language models spread their probability over actions that no single multiplier makes best at one offer. One query removes this waste and saves \(16.5\) to \(36.2\%\) of their fee, and two queries save \(25.5\) to \(40.5\%\). If they commit to one action, one query saves \(1.5\) to \(3.5\%\) and two save \(7.0\) to \(13.2\%\). For the trained routers, two queries save \(2.6\) to \(9.5\%\) if they give probabilities, and \(0.0\) to \(5.1\%\) if they commit.

Two published methods fit this picture. RouterBench \citep{hu2024} weighs the predicted accuracy of each action against its price, and the second query adds \(0.0\) to \(4.2\) points. RouteLLM \citep{ong2025} sends each problem to low or high effort whatever the price. Low effort is the cheapest action and high effort the most accurate one, so nothing can be saved at a fixed score (Appendix~\ref{app:menus}).

\paragraph{Do past runs replace queries?}
A stream of different problems needs no hypothetical query if accuracy is kept on average over the problems (Table~\ref{tab:runs}). The problems arrive at independent prices, and the wrapper sees only the action that the router takes at each run. After four runs the saving of the reassignment rule is \(32.5\) to \(37.9\%\) for the language models and \(6.6\) to \(14.4\%\) for the trained routers. After 100 runs the saving is within one point of its limit, choosing by price alone, for all six routers.

\begin{table}[t]\centering\small\caption{Past runs replace queries: saving in percent of the router's fee at equal measured accuracy, when a stream of problems arrives at independent prices and the wrapper sees only the action taken at each run. ``Price only'' is the limit. ``All 11'' queries the probabilities at every offer and keeps the score of every problem.}\label{tab:runs}
\setlength{\tabcolsep}{4pt}\begin{tabular}{lrrrrrr}\toprule
 & \multicolumn{4}{c}{Saving at run} & Price & All\\\cmidrule(lr){2-5}
Router & 1 & 4 & 16 & 100 & only & 11\\\midrule
Trained, small $\lambda$ & 4.1 & 14.4 & 20.4 & 22.3 & 22.8 & 13.9\\
Trained, medium $\lambda$ & 2.7 & 6.7 & 9.6 & 10.2 & 10.3 & 8.6\\
Trained, large $\lambda$ & 0.1 & 6.6 & 12.7 & 16.4 & 17.0 & 4.9\\\midrule
Qwen3.5-9B & 3.4 & 32.5 & 44.7 & 47.8 & 48.7 & 44.0\\
gpt-oss-20b & 5.2 & 33.7 & 41.8 & 43.7 & 43.5 & 40.8\\
gpt-oss-120b & 4.2 & 37.9 & 48.8 & 51.2 & 51.4 & 32.8\\
\bottomrule\end{tabular}\end{table}

\paragraph{What keeping every score costs.}
For all six routers the stream saves more than eleven probability queries on each problem do, because the queries keep the score of every problem and the stream only the average. The gap between ``all 11'' and ``price only'' is the cost of this stronger guarantee: \(1.7\) \([0.0,3.5]\) points for medium \(\lambda\), and \(3\) to \(19\) points with intervals above zero for the others.

\paragraph{When the router knows the problem.}
The six routers above know little about which problems gain more accuracy per dollar. We now let the trained ones also read one earlier run of every action on the same problem, as when a request recurs, and train them with the fee computed from the tokens of each problem. Accuracy and fees are measured on the other runs. We fixed the routers and the analysis before the evaluation on the 2,500 new problems. There, querying all eleven offers saves \(6.5\) \([3.5,7.4]\) points more than choosing by price alone for medium \(\lambda\), and \(25.3\) \([19.0,31.7]\) points more for large \(\lambda\), where choosing by price costs \(22\%\) more than the router itself. A single query whose answer is used together with the price (Appendix~\ref{app:answer}) gains \(6.8\) \([3.4,9.9]\) and \(12.9\) \([7.3,19.0]\) points over price alone. For small \(\lambda\), which weighs the fee least, price alone stays ahead of all eleven offers, by \(6.0\) \([-1.4,11.5]\) points. Both changes to the router are needed (Table~\ref{tab:informed}).

\subsection{Cloud jobs at real spot prices}\label{sec:spot}

\paragraph{Setup.}
We replay 13 measured batch jobs on nine EC2 machine types. An offer is the list of spot prices of an hour, an action is a machine type, and the quality measure of a job is its run time, so quality is lost when jobs take longer. Each job starts every hour of November 2026 in each of six zones, at the prices posted then and in time order. We leave out a type if another one is at least as fast and its run costs no more at every hour. In 67 of the 78 pairs of a job and a zone two to six types remain, and we use these pairs. Four policies choose among them, by lowest price, lowest price per core, deepest discount, or at random. This gives 268 cases. A wrapper sees only prices and the chosen type.

\begin{figure}[t]
\centering
\includegraphics[width=\linewidth]{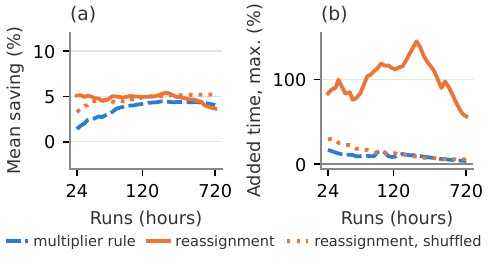}
\caption{Jobs that recur hourly at real spot prices, over 268 cases of a job, a zone, and a policy. (a) Mean saving up to each run, in percent of the cost of the policy, from the first day on. (b) Largest increase, over the cases, of the cumulative run time over that of the policy. At the end of the month it is \(56\%\) for reassignment and \(3.5\%\) for the multiplier rule. Reassignment loses quality because successive prices depend on each other: with the hours in random order (dotted; one order in (a), median over 20 in (b)) most of the increase disappears.}
\label{fig:runs}
\end{figure}

\paragraph{What happens to quality when prices depend on the past?}
Over the month the reassignment rule can lose much quality, and the multiplier rule loses at most a few percent (right end of Figure~\ref{fig:runs}b). Reassignment relies on independent runs. It lengthens the run time by up to \(56\%\), and by more than \(1\%\) in 50 of the 268 cases. With the hours in random order, the largest increase is only \(3\) to \(11\%\) in 20 such orders, so most of the loss comes from dependence between hours. The multiplier rule needs no independence and lengthens the run time by at most \(3.5\%\), and by more than \(1\%\) in 7 cases. Theorem~\ref{thm:sequence}(a) bounds the increase on every sequence.

\paragraph{Savings at spot prices.}
What the multiplier rule saves depends on the policy. On average over the cases, both rules save about \(4\%\) by the end of the month (Figure~\ref{fig:runs}a). The median saving of the multiplier rule is \(3.8\%\) for the discount policy and \(8.9\%\) for the random one. A simpler rule, which uses only the prices of the same hour and takes the cheapest run among the types no slower than the chosen one, saves \(0.0\) and \(1.8\%\) for these two policies. So most of the saving comes from using a type at other hours. The two policies that look for low prices leave nothing to save in the median. For them the multiplier rule costs \(0.4\) and \(0.2\%\) more in the median and at most \(1.0\%\) more (Appendix~\ref{app:spot}).

\section{Discussion}\label{sec:discussion}

\paragraph{Quality that depends on the offer.}
Quality can differ across providers of one model \citep{he2026}. Known differences give features \(b_{ij}\) that depend on the offer: the proofs of Theorems~\ref{thm:threshold} and~\ref{thm:pool} use only that costs and features are linear in the action law of each row, and then \(t=\dim\operatorname{span}_{i,j,j'}\{b_{ij}-b_{ij'}\}\). Each known way in which scores can err adds one feature and at most one query.

\paragraph{Conclusion.}
The number of queries that a saving requires is set by what must be kept, and not by the number of offers or actions. One query more than the number of independent quality measures always suffices, because a policy is optimal exactly when its convex cells meet. With fewer queries than the exact threshold \(L\le t+1\) there are policies whose saving no valid wrapper finds. With \(t+1\) or more, a wrapper that queries a uniform subset of offers guarantees the best possible fraction. At every policy it is also optimal up to a factor that depends only on the numbers of queries, offers, and actions. For six language model routers that give action probabilities, the second query adds \(1.5\) to \(9.0\%\) of the fee to the saving of the first. If a request recurs, its past runs supply the same information without any query. So a gateway can lower the cost of a router that it does not control, with two calls for one quality score or with a log of past runs. If quality has to hold only on average over many requests, choosing by price is enough, unless the policy knows which requests gain more quality per unit of cost.

\section*{Impact Statement}
This paper studies how access to a routing policy affects expected service costs at fixed quality. The results may inform the design of routing interfaces that expose probabilities or provide samples. The guarantees concern expected fees. Errors in quality scores, quality that depends on the offer, query latency, and added computation must be accounted for when evaluating a deployment.

\section*{AI Disclosure Statement}
We used Claude (Anthropic) to discuss research ideas, check proofs for possible errors, review related work, and improve the clarity of the writing.
We independently reviewed all suggestions and verified the mathematical arguments and claims about prior work.
We take full responsibility for the content of this paper.

\bibliographystyle{icml2027}
\bibliography{references}
\clearpage\onecolumn\appendix\captionsetup{hypcap=false}
\paragraph{Overview.}
Appendix~\ref{app:related} compares with further work. Appendices~\ref{app:threshold} and~\ref{app:runs} prove the results of Sections~\ref{sec:probability} and~\ref{sec:pool}. Appendices~\ref{app:stable} to~\ref{app:race} contain the extensions named in Sections~\ref{sec:freq} and~\ref{sec:weaker}: approximate and average guarantees, explicit fractions at fixed frequencies, and queries that return samples. Appendix~\ref{app:menus} gives the setup and all results for the routers. Appendix~\ref{app:answer} shows when the policy's answer improves on choosing by price. Appendix~\ref{app:spot} gives the setup and all results for the cloud jobs.

\section{Further related work}\label{app:related}

The full-information solution uses the same mass-conservation idea as replica--surrogate matching \citep{hartline2011match}. Those reductions match types or surrogate outcomes to protect welfare or incentive compatibility. \citet{dhrk17} construct sampling-based mechanism reductions and Bernoulli factories. \citet{glt19,glt20} study how query access constrains incentive-compatible or monotone transformations. Here the wrapper preserves feature means of each unknown policy, or its action law at fixed frequencies, and cost may never rise in expectation. The lower bound in Theorem~\ref{thm:threshold} tests functions of few rows on optimal policies rather than testing incentive compatibility.

The bound \(t+1\) in Theorem~\ref{thm:threshold}(a) is the counting argument by which a constrained decision problem with \(t\) constraints needs at most \(t\) extra randomizations \citep{ross1989}. The new content is that the resulting number of offers is an exact query threshold, which requires the lower bound in (c). That a decision tree with \(k\) queries computes a function of degree at most \(k\) is standard \citep{buhrman2002,kaniewski2015}. For fixed frequencies the cells of Section~\ref{sec:lower} are the cells of an arrangement of tropical hyperplanes, whose generic chambers are indexed by count vectors \citep[Theorem 2.9]{djs10}. In the matching-field literature linkage trees encode local changes of optimal assignments \citep[Lemma 3.3]{lohosmith}, and supported matching signs give orientations \citep[Lemma 3.8]{celaya2024}. These results describe which assignments are optimal. Lemma~\ref{lem:peel} is about functions on them, and it holds for any features and any one-sided constraints, where the cells are not those of a tropical arrangement.

Local conditions that imply global optimality are also known in mechanism design. Two-cycles suffice for cyclic monotonicity on convex domains with finitely many outcomes \citep{saks2005}, and local truthfulness extends along convex type spaces \citep{archer2014}. There convexity is assumed for the types. Here it is a property of the cells in the space of multipliers, and it is used for functions of a policy and not for the policy itself.

The multiplier in Theorem~\ref{thm:pool} plays the role of the dual prices that online allocation learns from a sample of requests \citep{devanur2009,agrawal2014}. Solving a program over all requests so far at every step is also known there \citep{kesselheim2018}. Those algorithms spend a budget that is given. Here the constraint is what an unknown policy does, it holds at every run and not only in total, and the loss is relative to the saving that the policy leaves. Conservative bandits \citep{wu2016} must stay close to the reward of a known baseline action, while here quality is compared with a policy that is seen only through its answers.

\section{Proofs of the threshold and of the fraction}\label{app:threshold}

This appendix completes the proofs of Theorems~\ref{thm:threshold} and~\ref{thm:universal}. Part (a) of Theorem~\ref{thm:threshold} was proved in Section~\ref{sec:subset}. We first treat the subset wrapper. Then we prove Theorem~\ref{thm:threshold}(b) and parts (a) and (b) of Theorem~\ref{thm:universal}. Next come Lemma~\ref{lem:peel} and with it Theorem~\ref{thm:threshold}(c), which also gives Theorem~\ref{thm:universal}(c), as shown in Section~\ref{sec:subset}. Numerical checks follow.

\paragraph{The subset wrapper.}
Given the set \(U\), the current offer has a conditional law proportional to \(r_i\) on \(U\). So the reassignment within \(U\) changes the features by an element of \(\mathcal K\) and saves \(G_U(P)\) divided by the probability of \(U\) under \(r\). A set \(U\) is chosen with probability \(\sum_{i\in U}r_i\big/\binom{m-1}{k-1}\). The mean over \(U\) proves validity and \eqref{eq:subset}.

\paragraph{Proof of Theorem~\ref{thm:threshold}(b).}
First let \(k\ge L\).
Let \(P\) be a policy and consider the replacements of its actions that satisfy the feature constraint. They are the weights \(x\ge0\) on triples \((i,j,j')\) with \(\sum x_{ijj'}(b_{j'}-b_j)\in \mathcal K\) and \(\sum_{j'}x_{ijj'}\le r_iP_{ij}\). The first condition alone defines a pointed polyhedral cone with finitely many extreme rays, which do not depend on \(P\). Fix one generator per ray. An optimal replacement is a sum \(\sum_ew_ee\) over generators \(e\). Dropping generators that do not save only increases the total saving, so \(G(P)\le\sum_ew_e\sigma_e\) over generators with saving \(\sigma_e>0\). If \(\operatorname{don}(e)\) is the set of entries \((i,j)\) with \(\sum_{j'}e_{ijj'}>0\), feasibility gives \(w_e\le c_1\pi_e\) with \(\pi_e=\min_{(i,j)\in\operatorname{don}(e)}P_{ij}\) and a constant \(c_1\) that depends only on the instance and \(r\). Hence \(G(P)\le c_2\max_e\pi_e\).

Let \(e\) attain the maximum. In each row take the entries in \(\operatorname{don}(e)\) and one most likely action, whose probability is at least \(1/d\). A policy supported on these entries has a positive saving, because \(e\) is available to it. By \eqref{eq:L} some set \(U\) with \(|U|\le L\) has a saving that uses only these entries. All of them have probability at least \(\pi_e/d\) under \(P\), and there are finitely many sets of entries. So \(G_U(P)\ge c_3\pi_e\) with \(c_3>0\) depending only on the instance and \(r\). Enlarging \(U\) to size \(\min(k,m)\) does not decrease \(G_U\), and \eqref{eq:subset} gives \(S(P)\ge\gamma G(P)\) for some \(\gamma>0\).

Now let \(k<L\). Part (c), proved below, applied to a policy that attains the maximum in \eqref{eq:L}, excludes a positive fraction. The assumption \(k\ge1\) is needed: if all features are equal, always taking the cheapest action saves without a query.

\paragraph{Proof of Theorem~\ref{thm:universal}(a).}
Let \(\kappa_1,\ldots,\kappa_{n_{\mathcal K}}\) generate \(\mathcal K\). The replacements that satisfy the feature constraint are the \(x\ge0\) for which some \(z\ge0\) solves \(\sum x_{ijj'}(b_{j'}-b_j)=\sum_lz_l\kappa_l\). These are \(t\) linear equations in \(W\), so each extreme ray of the cone of pairs \((x,z)\) has at most \(t+1\) nonzero entries and involves at most \(t+1\) offers. Decompose an optimal replacement into such rays. None has a negative saving, since otherwise dropping it would improve the optimum. For a \(k\)-subset \(U\), the rays that involve only offers in \(U\) are together an allowed replacement within \(U\). So \(G_U(P)\) is at least the sum of their savings. A ray with \(\ell\) offers lies in \(\binom{m-\ell}{k-\ell}\) of the subsets, and by \eqref{eq:subset} its saving is recovered with a factor of at least
\[
 \binom{m-\ell}{k-\ell}\Big/\binom{m-1}{k-1}\ \ge\ \binom{m-t-1}{k-t-1}\Big/\binom{m-1}{k-1}
 =\binom{k-1}{t}\Big/\binom{m-1}{t}.
\]

\paragraph{Proof of Theorem~\ref{thm:universal}(b).}
Let \(v_0,\ldots,v_t\in\R^t\) span \(\R^t\) and satisfy \(\sum_sv_s=0\), so that this is their only linear relation up to scaling. The offer law is uniform and \(\mathcal K=\{0\}\). The actions are a default with feature \(0\), hits \(h_s\) with feature \(v_s\), and replacements \(y_s\) with feature \(-v_s\), for \(0\le s\le t\). Call one offer the target. The default costs zero at every offer. At every offer other than the target each hit costs one. At the target every \(y_s\) costs \(\beta\) with \((t-1)/2<\beta<t\). All other costs are \(t+1\).

\emph{Hidden sets.} Let \(J\) be a set of \(t\) offers other than the target, let \(\sigma\) map \(J\) injectively to \(\{0,\ldots,t\}\), and let \(s\) be the value that \(\sigma\) misses. Under \(f_{J,\sigma}\) every offer \(i\in J\) uses the hit \(h_{\sigma(i)}\), and all others, including the target, use the default. Giving \(y_s\) to the target and the default to the offers in \(J\) keeps the features and saves \(t-\beta\). Take \(\theta\) with \(\langle\theta,v_{s'}\rangle=1\) for \(s'\ne s\), hence \(\langle\theta,v_s\rangle=-t\). At this \(\theta\) the actions of all offers except the target are best choices, \(y_s\) is the best choice of the target, and it beats the default by \(t-\beta\). By duality this reassignment is optimal, so \(G(f_{J,\sigma})=(t-\beta)/m\). The constant \(B\) of Section~\ref{sec:runs} does not depend on \(m\). For \(t=1\), \(v_0=1\), and \(\beta=\frac12\) we have \(B=6\) and \(G(f_{J,\sigma})=1/(2m)\). Every other action wastes at least \(t-\beta\) at the target, so a valid wrapper saves at most \(G(f_{J,\sigma})\) times the probability that it emits \(y_s\) at the target.

\emph{Blocked policies.} Consider policies in which every offer other than the target uses a hit or the default, and at least two of the \(t+1\) hits occur nowhere. Let \(S\) be the set of all \(s\) for which \(h_s\) occurs. A multiplier with \(\langle\theta,v_s\rangle=1\) for \(s\in S\) and \(\langle\theta,v_s\rangle\le1\) otherwise makes all these choices best. If the values outside \(S\) are equal, they are \(-|S|/(t+1-|S|)\ge-(t-1)/2>-\beta\), and the default is the only best choice of the target. If instead all values outside \(S\) but one, at \(s'\), are slightly below one, the value at \(s'\) is close to \(-t<-\beta\), and \(y_{s'}\) is the only best choice of the target. So with either action at the target the policy is optimal, and every optimal reassignment uses this action there. A valid wrapper must emit it.

\emph{Counting.} Consider a run at the target under \(f_{J,\sigma}\) whose queries do not contain all of \(J\). It has seen at most \(t-1\) different hits, so its answers are also given by blocked policies. If the target was not queried, two of them differ in the action at the target, and the wrapper would have to emit both. So the run never ends without a query of the target, and then it emits the default. Nor does it make \(k\) queries to other offers unless the first \(k-1\) of them contain \(J\): the last answer could also be the default, and then the run would end without a query of the target. Hence a run that emits \(y_s\) has found \(J\) within \(k-1\) queries to other offers. Fix the internal randomness, and let no offer be queried twice. The positions of the \(t\) hits among the \(k-1\) queries, and which hits they are, determine all queries made and thus \(J\) and \(\sigma\). So a deterministic wrapper succeeds for at most \(\binom{k-1}{t}(t+1)!\) of the \(\binom{m-1}{t}(t+1)!\) pairs \((J,\sigma)\). For a uniformly random pair the success probability is at most \(\binom{k-1}{t}/\binom{m-1}{t}\), and some pair does no better.

\paragraph{Duality.}
Equation \eqref{eq:dual} is linear programming duality for the reassignment within \(U\), where \(\theta\) is the multiplier of the feature constraint. The minimum is attained because \(\mathcal K\) is polyhedral. For every label \(x\) of row \(i\) the waste \(\phi_\theta(i,x)\) is convex in \(\theta\), as an affine function minus a minimum of affine functions. Each term of \eqref{eq:dual} is nonnegative, so \(G_V\le G_U\) for \(V\subseteq U\).

\begin{proof}[Proof of Lemma~\ref{lem:peel}]
We use induction on \(k\). For \(k=0\) the function \(H\) is constant. Give every row a best action at one \(\theta\in\Theta\). This policy has \(G=0\), so the constant is zero. Let \(k\ge1\) and write \(H=\sum_{|V|\le k}h_V\), where \(h_V\) depends on the labels of the rows \(V\). We show that for \(|U|=k\) there are functions \(s_j\) of the labels of the rows \(U\setminus\{j\}\) with
\begin{equation}\label{eq:claim}
 \Bigl|h_U(x)-\sum_{j\in U}s_j(x)\Bigr|\le N\,G_U(x)
\end{equation}
for all labels \(x\) of the rows \(U\), where \(N\) depends only on \(k\) and \(d\).

This suffices. Replace every \(h_U\) with \(|U|=k\) by its sum \(\sum_js_j\). The result \(H'\) has order at most \(k-1\) and differs from \(H\) at a policy \(g\) by at most \(N\binom mk\max_{|U|=k}G_U(g)\). In particular \(|H'|\le(1+N\binom mk)G\) at every policy, and by induction \(|H'(g)|\le c'\max_{|V|=k-1}G_V(g)\) with \(c'\) depending only on \(m\), \(k\), and \(d\). Since the last maximum is at most \(\max_{|U|=k}G_U(g)\), both bounds together prove the lemma.

\emph{Local differences.} Let \(U=\{1,\ldots,k\}\) and \(h=h_U\), extended linearly in each argument to differences of labels. Let \(\theta\in\Theta\) and \(\varepsilon\ge0\). If \(\sum_{i\in U}r_i\phi_\theta(i,w_i)\le\varepsilon\) for all \(2^k\) choices of \(w_i\in\{x_i,x_i'\}\), then
\begin{equation}\label{eq:local}
 |h(x_1-x_1',\ldots,x_k-x_k')|\le2^k\varepsilon .
\end{equation}
To see this, give each row outside \(U\) a best action at \(\theta\). By \eqref{eq:dual} the \(2^k\) policies with \(x_i\) or \(x_i'\) in the rows of \(U\) have \(G\le\varepsilon\), so \(|H|\le\varepsilon\) at all of them. In the \(k\)-fold difference of \(H\) every \(h_V\) with \(V\ne U\) drops out, because it does not depend on some row of \(U\).

\emph{A cube of multipliers.} Fix labels \(x=(x_1,\ldots,x_k)\) of the rows \(U\). For \(S\subseteq U\) let \(\theta_S\) attain the minimum in \eqref{eq:dual} for the rows \(S\) and the labels \(x_i\), \(i\in S\). It is chosen as a function of these labels only, and \(\theta_\emptyset\) is one fixed point of \(\Theta\). Cut \(Q=[0,1]^k\) into the \(k!\) simplices on which the order of the coordinates is fixed. The corners of each are the indicator vectors \(\ones_{S_0},\ldots,\ones_{S_k}\) of a chain \(\emptyset=S_0\subset\cdots\subset S_k=U\). Let \(\psi:Q\to\Theta\) be affine on each simplex with \(\psi(\ones_S)=\theta_S\). A point \(u\in Q\) gets the labels \(y_i(u)=x_i\) if \(u_i=1\), and otherwise \(y_i(u)\) is the first action, in a fixed order, that is best for row \(i\) at \(\psi(u)\). In a simplex that contains \(u\), the weights of the corners \(\ones_S\) with \(i\in S\) add up to \(u_i\). So only corners with \(i\in S\) occur if \(u_i=1\), and only corners with \(i\notin S\) if \(u_i=0\). This gives two properties.
\begin{enumerate}
\item[(i)] Let \(T\) be the set of all \(i\) with \(u_i=1\). Then \(\sum_{i\in T}r_i\phi_{\psi(u)}(i,x_i)\le G_U(x)\). For \(\psi(u)\) is a convex combination of points \(\theta_S\) with \(T\subseteq S\), the left side is convex in the multiplier, and at \(\theta_S\) it is at most \(\sum_{i\in S}r_i\phi_{\theta_S}(i,x_i)=G_S(x)\le G_U(x)\).
\item[(ii)] If \(u_j=0\), then \(\psi(u)\) and \(y_1(u),\ldots,y_k(u)\) do not depend on \(x_j\).
\end{enumerate}

\emph{Cutting the cube.} In each of the \(k!\) simplices, cut along all hyperplanes on which two actions are equally good for a row \(i\in U\), that is \(C_{ia}-\langle\psi(u),b_a\rangle=C_{ia'}-\langle\psi(u),b_{a'}\rangle\) for two actions \(a,a'\). An equation that holds on a whole simplex, or nowhere in it, cuts nothing. On a common face of two simplices both cuts are given by the same equations, since \(\psi\) is continuous. So the pieces form a polyhedral complex, and the number of its faces is bounded in terms of \(k\) and \(d\). On the relative interior of a face, the set of best actions of each row of \(U\) and the set \(T\) are constant, and so are the labels \(y_i\). An action that is best there is also best on the whole closed face, and a coordinate that is one there is one on the whole closed face. Take the barycentric subdivision. Its small simplices belong to the chains \(Z_0\subset Z_1\subset\cdots\) of faces, their vertices are the barycenters of these faces, and we order them by dimension. Let \(v_0\) be the first vertex of a small simplex with \(k+1\) vertices, and \(\theta=\psi(v_0)\). The vertex \(v_0\) lies in all faces of the chain. So each label \(y_i(v)\) at a vertex \(v\) of this simplex is a best action at \(\theta\), or it is \(x_i\) and the \(i\)-th coordinate of \(v_0\) is one. By (i) these labels satisfy the condition of \eqref{eq:local} with \(\varepsilon=G_U(x)\), whichever two of them we take in each row.

\emph{Telescoping.} For \(0\le p\le k\) let \(Q_p=\{u\in Q:u_1=\cdots=u_p=1\}\), a face of dimension \(n=k-p\), on which \(y_i=x_i\) for \(i\le p\). For the vertices \(v_0<\cdots<v_n\) of a small \(n\)-simplex in \(Q_p\), in this order, put
\[
 F_p(v_0,\ldots,v_n)=h\bigl(x_1,\ldots,x_p,\;y_{p+1}(v_1)-y_{p+1}(v_0),\;\ldots,\;y_k(v_n)-y_k(v_{n-1})\bigr),
\]
and for the vertices \(w_0<\cdots<w_{n-1}\) of one of its sides put
\[
 E_p(w_0,\ldots,w_{n-1})=h\bigl(x_1,\ldots,x_p,\;y_{p+1}(w_0),\;y_{p+2}(w_1)-y_{p+2}(w_0),\;\ldots,\;y_k(w_{n-1})-y_k(w_{n-2})\bigr).
\]
For \(n\ge1\) these satisfy
\begin{equation}\label{eq:telescope}
 F_p(v_0,\ldots,v_n)=\sum_{l=0}^n(-1)^lE_p(v_0,\ldots,\widehat{v_l},\ldots,v_n),
\end{equation}
where the hat marks an omitted vertex. To see this, for \(0\le l\le n-1\) let \(R_l\) be the value of \(h\) with \(x_1,\ldots,x_p\) in the first rows, \(y_{p+1}(v_0)\) in row \(p+1\), and in row \(p+1+s\), \(1\le s\le n-1\), the difference of the labels at \(v_s\) and \(v_{s-1}\) if \(s\le l\), and at \(v_{s+1}\) and \(v_s\) if \(s>l\). For \(0<l<n\), omitting \(v_l\) puts the difference of the labels at \(v_{l+1}\) and \(v_{l-1}\) in row \(p+1+l\). Splitting it at \(v_l\) gives the term \((-1)^l(R_l+R_{l-1})\). The term for \(l=n\) is \((-1)^nR_{n-1}\). So the terms with \(l\ge1\) add up to \(-R_0\), and the term for \(l=0\) minus \(R_0\) is \(F_p\).

Add \eqref{eq:telescope} over all small \(n\)-simplices of \(Q_p\), each with the sign \(\delta\) of \(\det(v_1-v_0,\ldots,v_n-v_0)\) in the coordinates \(u_{p+1},\ldots,u_k\). If a side with vertices \(w_0<\cdots<w_{n-1}\) arises by omitting \(v=v_l\), then \((-1)^l\delta\) is the sign of \(\det(w_0-v,\ldots,w_{n-1}-v)\), which changes when \(v\) crosses the plane of this side. A side that is not in the boundary of \(Q_p\) belongs to two small simplices, which lie on different sides of its plane, so it cancels. What remains is a signed sum of \(E_p\) over the faces \(u_j=0\) and \(u_j=1\) of \(Q_p\), \(j>p\).

On \(u_j=0\) neither the subdivision nor any label in \(E_p\) depends on \(x_j\), by (ii). On \(u_j=1\) with \(j>p+1\) row \(j\) has the constant label \(x_j\), and \(E_p=0\) because it contains a difference of labels of row \(j\). The face \(u_{p+1}=1\) is \(Q_{p+1}\), and there \(E_p=F_{p+1}\). The sign there is that of \(\det(w_1-w_0,\ldots,w_{n-1}-w_0)\) in the coordinates \(u_{p+2},\ldots,u_k\), because the first coordinate of every \(w_s-v\) is the same positive number. Write \(\equiv\) for equality up to a sum of functions of \(x\) that each do not depend on one of \(x_1,\ldots,x_k\), and \(\Sigma_p\) for the signed sum of \(F_p\) over \(Q_p\). Then \(\Sigma_p\equiv\Sigma_{p+1}\) for every \(p<k\). Since \(Q_k\) is the single corner \((1,\ldots,1)\), this gives \(h(x_1,\ldots,x_k)=\Sigma_k\equiv\Sigma_0\). By \eqref{eq:local} every \(F_0\) is at most \(2^kG_U(x)\) in absolute value, so \(|\Sigma_0|\le N\,G_U(x)\), where \(N\) is \(2^k\) times the largest number of small \(k\)-simplices. This is \eqref{eq:claim}.
\end{proof}

\paragraph{Proof of Theorem~\ref{thm:threshold}(c).}
Fix a valid wrapper with cap \(k\ge1\) and a policy \(P\). The labels of row \(i\) are the \(d\) actions and the law \(P_i\). On policies whose rows are labels, the cost of the policy is a sum of functions of one row, and the cost of the wrapper is a sum of functions of at most \(k\) rows, since the wrapper sees at most \(k\) labels before it acts. So \(H=S_A\) has order at most \(k\), and \(0\le H\le G\) because the wrapper is valid. Lemma~\ref{lem:peel} at \(g=P\) gives the bound.

\paragraph{The constant in part (c).}
The constant \(c\) cannot be one. With fixed frequencies, let three equally likely offers have the costs \((1,3,2)\), \((2,1,3)\), and \((4,5,2)\), and let a policy take the actions \(2,3,1\) there. Then a wrapper with cap two saves twice the largest \(G_U\) with \(|U|=2\).

\paragraph{Numerical checks.}
For 804 random instances with up to four offers, four actions, and two features, including ties, mixed labels, and one-sided constraints, we computed the span of all functions of order \(k<L\) on the optimal policies. In no case was there a function that vanishes there and not at a policy where no \(k\) offers show a saving, and \(L\le t+1\) held throughout. For \(k=3\) and three features, 16 of 210 random instances had a policy whose cells meet three at a time but not all together, and the same test found no exception. We also carried out the construction in the proof of Lemma~\ref{lem:peel} on 236 random instances with \(k\le3\) and up to 1{,}668 small simplices. The corners of the cube were moved slightly to keep ties apart. In all instances \(h(x)\) was the signed sum of the differences plus terms that each miss one label, and at the first vertex of every small simplex its labels wasted at most what \(x\) wastes at a corner of the cube. A separate implementation solves the linear program over all randomized adaptive wrappers. On 405 further instances with three or four offers, the largest saving at a policy that needs \(\ell\) offers to show a saving was zero to solver precision for every cap below \(\ell\). On the instances of Theorem~\ref{thm:universal}(b) the program returns \(\binom{k-1}{t}/\binom{m-1}{t}\) in all 14 cases tested, with \(t\le2\) and up to six offers.

\section{Proofs for recurring requests}\label{app:runs}

This appendix proves Theorem~\ref{thm:pool} part by part, adds a faster rate for laws with a unique best multiplier, and then proves Theorem~\ref{thm:sequence}. Let \(\mc M_n\) be the multiset of the first \(n\) observations, and let \(q_n\) be the replacement of the current law \(p_n\). It is a function of \(\mc M_n\) and \(O_n\).

\paragraph{Part (a).}
Let \(f_n\) be the change of feature \(\ell\) at run \(n\), that is \(b^\ell\) at the emitted action, drawn from \(q_n\) with fresh randomness \(\xi_n\), minus \(\sum_jp_{nj}b^\ell_j\). Let \(\mc G_n\) be generated by \(\mc M_n\), by all \(O_s\) with \(s>n\), and by all \(\xi_s\) with \(s>n\). Given \(\mc G_n\), the observation \(O_n\) is a uniform element of \(\mc M_n\). Hence \(\E[f_n\mid\mc G_n]\) is the average change over \(\mc M_n\), which is zero for \(\mathcal K=\{0\}\) and nonnegative for \(\mathcal K=\R^F_{\ge0}\). In the same way the mean change of the vector of features lies in \(\mathcal K\), and the mean cost does not rise, for every cone. For \(s>n\) the multiset \(\mc M_s\) is determined by \(\mc M_n\) and the later observations, so \(f_s\) is \(\mc G_n\)-measurable. Thus \(f_T,f_{T-1},\ldots,f_1\) are martingale differences for \(\mathcal K=\{0\}\). Each lies in an interval of length \(2w\), where \(w=\max_jb^\ell_j-\min_jb^\ell_j\). The Azuma--Hoeffding inequality gives \(\Prb(|\sum_nf_n|\ge x)\le2\exp(-x^2/(2Tw^2))\), which is the claim. For \(\mathcal K=\R^F_{\ge0}\) apply its lower tail. Only exchangeability was used.

\paragraph{Part (b): formulas.}
Let \(\hat\phi_\theta=\frac1n\sum_{s=1}^n\phi_\theta(O_s)\). By linear programming duality the best mean saving on the \(n\) observations is \(\min_{\theta\in\Theta}\hat\phi_\theta\), and by exchangeability \(S_n=\E\min_{\theta\in\Theta}\hat\phi_\theta\). The function \(\hat\phi_\theta\) is nonnegative, and it is affine on the cells of the arrangement of the hyperplanes \(\langle\theta,b_j-b_{j'}\rangle=C_{ij}-C_{ij'}\), for observed offers \(i\), and \(\langle\theta,\kappa_l\rangle=0\). The cells contain no line, because the differences \(b_j-b_{j'}\) span \(W\). So a minimum over \(\Theta\) is attained at a vertex in \(\Theta\). A vertex is the only solution of \(t\) of these equations. Their right sides are at most \(\omega\) in absolute value, so \(|\theta|\le\varrho\omega\), and \(0\le\phi_\theta\le\omega+D|\theta|\le B\) at every offer.

For every \(\theta\in\Theta\) we have \(\E\,\phi_\theta(O_1)\ge\bar G\). A response to \(O_1\) whose mean feature change is \(\kappa\in\mathcal K\) saves \(\E\,\phi_\theta(O_1)\) minus its own mean waste and minus \(\langle\theta,\kappa\rangle\), which is at most \(\E\,\phi_\theta(O_1)\).

\paragraph{Monotonicity.}
The average of \(n+1\) numbers is the average of the \(n+1\) averages that leave one out, and the minimum over \(\theta\) of an average is at least the average of the minima. So \(S_{n+1}\ge S_n\). Averaged over the other observations, the rule at run \(n\) is an allowed response to \(O_n\), so \(S_n\le\bar G\).

\paragraph{Loss.}
Let \(\Lambda=t\log(nd^2+n_{\mathcal K})\). If \(n<2t\), the bound in (b) is at least \(3\bar G\sqrt{(\log4)/2}>\bar G\), since \(\bar G\le\omega\le B\), and there is nothing to prove. Let \(n\ge2t\). There are at most \(nd^2+n_{\mathcal K}\) equations and thus at most \(e^\Lambda\) choices of \(t\) of them. Consider those with a single solution \(\theta\) and \(\theta\in\Theta\). Each involves a set \(J\) of at most \(t\) observations. Given these, its vertex \(\theta\) is fixed, and the variables \(\phi_\theta(O_s)\), \(s\notin J\), are independent with values in \([0,B]\) and means of at least \(\bar G\). By the multiplicative Chernoff bound
\[
 \Prb\Bigl(\sum_{s\notin J}\phi_\theta(O_s)\le(1-\delta)(n-t)\bar G\Bigr)\le e^{-a\delta^2},\qquad a=\frac{(n-t)\bar G}{2B},\quad 0<\delta<1 .
\]
The terms with \(s\in J\) are nonnegative. So \(\min_\theta\hat\phi_\theta\ge(1-Z)(1-t/n)\bar G\) with a random variable \(0\le Z\le1\) that exceeds \(\delta\) with probability at most \(e^{\Lambda-a\delta^2}\). Hence
\[
 \E Z\le\sqrt{\Lambda/a}+\int_{\sqrt{\Lambda/a}}^\infty e^{\Lambda-a\delta^2}\,d\delta\le\sqrt{\Lambda/a}\,\Bigl(1+\frac1{2\Lambda}\Bigr)\le1.25\sqrt{\Lambda/a},
\]
because \(\Lambda\ge\log8\). Since \(n-t\ge n/2\), the loss is at most \(\frac tn\bar G+2.5\sqrt{\Lambda B\bar G/n}\). The first term is at most \(\frac12\sqrt{\Lambda B\bar G/n}\), because \(\frac tn\le\sqrt{\frac t{2n}}\), \(\Lambda\ge t\log8\), and \(\bar G\le B\). This is the bound in (b).

\paragraph{Start and limit.}
So \(S_n\to\bar G\). For \(|\theta|\le\varrho\omega\) the functions \(\phi_\theta\) are bounded by \(B\) and have Lipschitz constant \(D\) in \(\theta\), so the law of large numbers holds uniformly and \(\bar G=\min_\theta\E\,\phi_\theta(O_1)\) over the points of \(\Theta\) with \(|\theta|\le\varrho\omega\). Since \(\phi_\theta(i,p)\) is affine in \(p\), this value is the same for a law and for an action drawn from it. Now suppose that \(S_{t+1}=0\). Then almost surely the closed convex sets \(\{\theta\in\Theta:\phi_\theta(O_s)=0\}\) of every \(t+1\) observations meet. By Helly's theorem those of any \(n\) observations do, so \(S_n=0\) for all \(n\), and \(\bar G=0\).

\paragraph{Part (c).}
Suppose that at run \(n\) a rule has a mean feature change in \(\mathcal K\) for all exchangeable \(O_1,\ldots,O_n\). Take a multiset \(\mc M\) of \(n\) observations and present it in a uniformly random order. This is exchangeable, and the last observation is uniform on \(\mc M\). Averaging the output of the rule over the orderings with a given last element gives one replacement for each element of \(\mc M\), and the total feature change of these replacements lies in \(\mathcal K\). So their mean saving is at most \(\min_{\theta\in\Theta}\frac1n\sum_{o\in\mc M}\phi_\theta(o)\). In any exchangeable sequence all orderings of the observed multiset are equally likely, and taking the mean over \(\mc M\) gives \(S_n\).

Now let \(\mathcal K=\{0\}\), and let the rule be valid for independent draws from every law. Let \(f(o)\) be its mean feature change on the sequence \(o=(o_1,\ldots,o_n)\). For a law \(\nu\) on finitely many observations validity says that \(\sum_o\nu(o_1)\cdots\nu(o_n)f(o)=0\). As \(\nu\) varies this is a homogeneous polynomial that vanishes on a simplex, so all its coefficients vanish. The coefficients are the sums of \(f(o)\) over the orderings \(o\) of one multiset. So the change is zero in the mean over the orderings of every multiset, and the argument above applies. If the observations are the laws \(P_i\) of one policy, let \(\nu\) range over the offer laws.

For a score that may not fall, validity for independent draws, and thus for mixtures of them, is not enough. Let actions with scores \(0,1,\frac32,2\) cost \(0,9,\frac32,\frac{103}2\) at one offer and \(0,18,16,20\) at the other, and let the policy use the action with score \(1\) at both offers, which are equally likely. Then \(S_2=9.125\). Change the rule at run two as follows. If two observations are the same one of these two, raise the total score by \(\frac12\), and if they are the two different ones, lower it by \(\frac12\). If \(\nu_1\) and \(\nu_2\) are their probabilities under any law, the mean score changes by \(\frac14(\nu_1-\nu_2)^2\ge0\). The saving is \(7.75\), \(5.5\), and \(12.75\) on the three pairs, and \(9.6875\) on average.

\paragraph{Part (d).}
Let actions \(0\) and \(1\) have scores \(0\) and \(1\), let \(\varepsilon=2/\beta\le\frac12\), and let three offers have probabilities \(\varepsilon,\varepsilon,1-2\varepsilon\). At the first offer both actions cost the same, and the policy uses action \(0\). At the second and the third, action \(1\) costs one more, and the policy uses action \(1\) at the second and action \(0\) at the third. At a multiplier \(\theta\in[0,1]\) they waste \(\theta\), \(1-\theta\), and \(0\), and no multiplier outside \([0,1]\) does better. So if \(N_1,N_2\) count the first two offers among \(n\) observations, the best mean saving is \(\min(N_1,N_2)/n\), both for \(\mathcal K=\{0\}\) and for \(\mathcal K=\R_{\ge0}\). Here \(\omega=D=\varrho=1\) and \(B=2\), and \(\bar G=\varepsilon=B/\beta\). First, \(\E\min(N_1,N_2)\le\E N_1N_2=n(n-1)\varepsilon^2\), so \(S_n\le(n-1)\varepsilon\bar G=2(n-1)\bar G/\beta\). Second, \(\bar G-S_n=\E|N_1-N_2|/(2n)\). The difference \(X=N_1-N_2\) is a sum of \(n\) independent variables with values in \(\{-1,0,1\}\), so \(\E X^2=v=2\varepsilon n\) and \(\E X^4\le v+3v^2\). H\"older's inequality gives \(\E|X|\ge(\E X^2)^{3/2}(\E X^4)^{-1/2}\ge v/\sqrt{1+3v}\), which is at least \(\frac12\sqrt v\) for \(v\ge1\), that is for \(n\ge\beta/4\). Hence \(\bar G-S_n\ge\frac14\sqrt{2\varepsilon/n}=\frac14\sqrt{B\bar G/n}\). \qed

\paragraph{Faster convergence.}
Let there be finitely many offers, and let \(\mathcal V\) be the set of vertices in \(\Theta\) of the arrangement above for all offers. If one \(\theta^\star\in\mathcal V\) attains \(\bar G\) and all others exceed it by at least \(\Delta>0\), the loss \(\sum_{n\le T}(\bar G-S_n)\) stays below \(5B^2\log|\mathcal V|/\Delta\) for all \(T\). To see this, note that
\[
 \bar G-S_n=\E\max_{\theta\in\mathcal V}(\hat\phi_{\theta^\star}-\hat\phi_\theta)\le\sum_{\theta\ne\theta^\star}\E\pos{\hat\phi_{\theta^\star}-\hat\phi_\theta}
\]
and Hoeffding's lemma also gives \(\bar G-S_n\le B\sqrt{\log|\mathcal V|/(2n)}\). Each difference is an average of independent variables with mean at most \(-\Delta\) and range of length \(2B\), so it exceeds \(u\ge0\) with probability at most \(\exp(-n(\Delta+u)^2/(2B^2))\). Integrating over \(u\), the sum is at most \(|\mathcal V|\frac{B^2}{n\Delta}e^{-n\Delta^2/(2B^2)}\). Use the second bound for \(n\le n_0=4B^2\log|\mathcal V|/\Delta^2\), which gives at most \(B\sqrt{2n_0\log|\mathcal V|}=2\sqrt2\,B^2\log|\mathcal V|/\Delta\) in total. For \(n>n_0\) we have \(|\mathcal V|e^{-n\Delta^2/(2B^2)}\le e^{-n\Delta^2/(4B^2)}\), and these runs lose at most
\[
 \frac{B^2}{n_0\Delta}\,\frac1{|\mathcal V|}\Bigl(1+\frac{4B^2}{\Delta^2}\Bigr)
 \le\frac{\Delta}{4|\mathcal V|\log|\mathcal V|}+\frac{B^2}{\Delta\,|\mathcal V|\log|\mathcal V|}\le1.31\,\frac{B^2\log|\mathcal V|}\Delta ,
\]
since \(\Delta\le B\) and \(|\mathcal V|\ge2\).

\paragraph{Numerical checks.}
On 333 random instances with one or two features we enumerated all sequences of up to three observed actions. The feature change was zero and the saving equal to \(S_n\) at every run, changes at different runs were uncorrelated, and \(S_n\) was monotone. A linear program over all rules that are valid for every law returned exactly \(S_n\). No saving occurred before enough offers were seen to show one, and both bounds on the total loss held. On 152 further instances with continuous prices, \(n\) from 2 to 128, and one or two features, kept or not to fall, the bound in (b) always held, and the loss was at most \(5\%\) of it. On the instances of (d), exact enumeration for \(\beta\) from 4 to 200 gives a loss between \(0.33\) and \(0.5\) times \(\sqrt{B\bar G/n}\) for \(n\ge\beta/4\).

\paragraph{Proof of Theorem~\ref{thm:sequence}.}
\emph{Part (a).} The cone \(\Theta\) is the dual cone of \(\mathcal K\) in \(W\), so by Moreau's decomposition \(\Pi_\Theta(x)-x\in\mathcal K\) for \(x\in W\). Hence \(\theta_{s+1}=\theta_s+\eta g_s+\eta\kappa_s\) with \(\kappa_s\in\mathcal K\). Summing, the total feature change \(-\sum_sg_s\) equals \((\theta_1-\theta_{T+1})/\eta+\sum_s\kappa_s\), which gives the distance. Since \(a_s\) is a minimizer, \(\langle\theta_s,g_s\rangle\le\sum_jp_{sj}C_{I_sj}-C_{I_sa_s}\le\omega\). A projection onto a cone does not increase the norm, so \(|\theta_{s+1}|^2\le|\theta_s|^2+2\eta\langle\theta_s,g_s\rangle+\eta^2|g_s|^2\), and the bound on \(|\theta_{T+1}|\) follows. For one score let \(\Theta=[0,\infty)\). If \(\theta_s>\bar\theta\), only an action with the largest score is a minimizer, so \(g_s\le0\) and \(\theta_{s+1}\le\theta_s\). If \(\theta_s\le\bar\theta\), then \(\theta_{s+1}\le\bar\theta+\eta D\). So \(\theta_{T+1}\le\max(\theta_1,\bar\theta+\eta D)\), and the total falls by \(\sum_sg_s\le(\theta_{T+1}-\theta_1)/\eta\). For \(\mathcal K=\{0\}\) we have \(\Theta=\R\), and in the same way \(\theta_{T+1}\ge\min(\theta_1,-\bar\theta-\eta D)\). The total change is \((\theta_1-\theta_{T+1})/\eta\), which is at most \((\bar\theta+|\theta_1|)/\eta+D\) in absolute value.

\emph{Part (b).} By definition of \(\phi\) the saving at run \(s\) is \(\phi_{\theta_s}(I_s,p_s)+\langle\theta_s,g_s\rangle\). The inequality for \(|\theta_{s+1}|^2\) gives \(\sum_s\langle\theta_s,g_s\rangle\ge(|\theta_{T+1}|^2-|\theta_1|^2)/(2\eta)-\eta D^2T/2\).

\emph{Part (c).} Let \(s'=\max(s-\tau,0)\). The multiplier \(\theta_{s'+1}\) is a function of the first \(s'\) runs, and by duality for the conditional law \(\E\,\phi_{\theta_{s'+1}}(I_s,p_s)\ge\E\min_{\theta\in\Theta}\E[\phi_\theta(I_s,p_s)\mid\text{runs up to }s']=\E G^\tau_s\). A projection is nonexpansive, so \(|\theta_s-\theta_{s'+1}|\le(\tau-1)\eta D\), and \(\theta\mapsto\phi_\theta(i,p)\) has Lipschitz constant \(D\). Hence \(\E\phi_{\theta_s}(I_s,p_s)\ge\E G^\tau_s-(\tau-1)\eta D^2\). Insert this into (b). \qed

On 587 sequences of 300 runs with one to three features, in most of which an opponent chose the policy's action after seeing the multiplier, all bounds of (a) and (b) held at every run. For 114 Markov chains of prices we enumerated all paths, and (c) held for \(\tau=1,2,4\).

\section{Approximation and average budgets}\label{app:stable}

This appendix shows how much a wrapper gains if it violates the constraint a little or sometimes exceeds the cap: no more than in proportion to the violation. The reason is that a saving of zero, where no \(k\) offers show one, comes from a linear identity. By linear duality, Lemma~\ref{lem:peel} says that evaluation at such a policy \(f\) is a finite combination of evaluations at optimal policies,
\begin{equation}\label{eq:extrapolate}
 H(f)=\sum_{g:\,G(g)=0}w_gH(g)
 \quad\text{for all }H\text{ of order at most }k .
\end{equation}
Let \(A_k(f)\) be the smallest total positive weight \(\sum_g[w_g]_+\), and \(\omega=\max_i(\max_jC_{ij}-\min_jC_{ij})\).

\begin{theorem}[Price of approximation and overruns]\label{thm:stable}
Let \(1\le k<L\), and let \(f\) be a policy with \(G(f)>0\) and \(G_U(f)=0\) for all \(|U|\le k\). Suppose that at every policy a wrapper makes more than \(k\) queries with probability at most \(q\), its output law is within total variation \(\varepsilon\) of a joint law with offer law \(r\) that satisfies the feature constraint in \eqref{eq:valid}, and \(S_A(P)\ge\gamma G(P)\) with \(\gamma\ge0\). Then
\[
 \gamma\le\frac{\omega A_k(f)}{G(f)}\,(\varepsilon+q).
\]
Conversely, for every \(\varepsilon\in[0,1]\) a one-query wrapper satisfies both conditions with \(\gamma=\varepsilon\).
\end{theorem}

\paragraph{Existence of the representation.}
Let \(\mathcal H_k\) be the finite-dimensional space of functions of order at most \(k\) on policies whose rows are labels, and let \(G_U(f)=0\) for all \(|U|\le k\). If \(H\in\mathcal H_k\) vanishes at all optimal policies, then \(|H|\le aG\) for some number \(a\), since there are finitely many policies, and Lemma~\ref{lem:peel} for \(H/a\) gives \(H(f)=0\). Evaluation at \(f\) therefore lies in the span of the evaluations at optimal policies, which is \eqref{eq:extrapolate}. Constants belong to \(\mathcal H_k\), so \(\sum_gw_g=1\) and \(A_k(f)\ge1\). For each \(f\) the smallest positive weight is the value of a linear program.

\begin{proof}[Proof of Theorem~\ref{thm:stable}]
Let \(H\) be the saving on label policies, and \(H'\) the saving when a run that attempts query \(k+1\) stops and outputs the costliest action for its offer. Then \(H'\) has order at most \(k\) and \(H-\omega q\le H'\le H\). If \(G(g)=0\), moving mass \(\varepsilon\) changes the cost by at most \(\omega\varepsilon\), so \(0\le H(g)\le\omega\varepsilon\). The weights in \eqref{eq:extrapolate} sum to one, so the negative ones total \(A_k(f)-1\). Applying \eqref{eq:extrapolate} to \(H'\) gives \(H'(f)\le A_k(f)\omega\varepsilon+(A_k(f)-1)\omega q\). Add \(\omega q\).

For the converse, query the current row. With probability \(\varepsilon\) output a cheapest action for that offer, and otherwise sample from the row. The saving is \(\varepsilon\) times the excess of the original cost over \(\sum_ir_i\min_jC_{ij}\).
\end{proof}

\begin{corollary}[Average budget]\label{cor:average}
Let \(\mathcal K=\{0\}\), \(t\ge1\), \(L\ge2\), and \(0<\zeta\le L-1\). Consider valid wrappers with at most \(1+\zeta\) queries on average at every policy, and let \(\gamma_L\) be a fraction attainable with the hard cap \(L\). The best fraction \(\gamma\) satisfies
\[
 \frac{\gamma_L}{L-1}\,\zeta\ \le\ \gamma\ \le\ \frac{\omega A_{L-1}(f)}{(L-1)\,G(f)}\,\zeta
\]
for every \(f\) attaining the maximum in \eqref{eq:L}.
\end{corollary}
\begin{proof}
For the lower bound, run the capped wrapper with probability \(\zeta/(L-1)\) and otherwise sample from the queried current row. For the upper bound, take two constant policies at actions whose features are distinct extreme points of the convex hull of all \(b_j\). Validity forces every output at such a policy to have its feature vector. A run that makes no query has the same output law at both, so it has probability zero. Hence at least \(L\) queries are made with probability at most \(\zeta/(L-1)\). Apply Theorem~\ref{thm:stable} with \(k=L-1\) and \(\varepsilon=0\).
\end{proof}

\paragraph{The ring.}
Let the \(n\) rows have cost one at their own action, zero at the successor, and more than \(n\) elsewhere. For \(S\subseteq[n]\) let \(f_S\) use the successor on rows in \(S\) and the own action on the others. An assignment with the same action frequencies and a lower cost cannot use an edge of cost above \(n\). The remaining edges form a single cycle of length \(2n\), in which row and column totals determine the assignment except for the exchange of \(f_\emptyset\) with \(f_{[n]}\). Thus \(f_S\) is optimal for every nonempty \(S\). A function of order below \(n\) has zero mixed difference over this cube, so \(H(f_\emptyset)=\sum_{S\ne\emptyset}(-1)^{|S|+1}H(f_S)\). The positive weights sum to \(2^{n-1}\), which bounds \(A_{n-1}(f_\emptyset)\). At this policy the linear program returns the same values, \(4\) and \(8\), for \(n=3,4\).

\section{Explicit guarantees at fixed frequencies}\label{app:frequencies}

This appendix treats the case of unknown quality from Section~\ref{sec:freq}. It describes savings by cycles, gives explicit fractions for fewer than \(d\) queries, shows how a guarantee degrades when offers become rare, and proves Corollary~\ref{cor:freq} and Proposition~\ref{prop:prices}.

\paragraph{Cycles.}
Let \(b_j=e_j\) and \(\mathcal K=\{0\}\). The difference between two joint laws of offer and action with the same offer law and the same action frequencies decomposes into sign-compatible simple alternating cycles in the bipartite offer--action graph. Such a cycle uses distinct rows and distinct donor actions, where the donor action of a row is the action it gives up. A swap is a cycle of length two. So a set of offers on which \(P\) has a saving contains the rows of an improving cycle whose donors \(P\) uses, and the minimum in \eqref{eq:L} is the length of a shortest improving cycle. Choosing the donors in the rows of that cycle and any used action elsewhere gives a deterministic policy whose shortest improving cycle is at least as long. Hence \(L=L(C)\), which is the first statement of Corollary~\ref{cor:freq}. Equivalently, \(\bar L(C)\) is the largest \(\ell\) for which some assignment of \(\ell\) distinct actions to \(\ell\) rows has an improving \(\ell\)-cycle and no shorter one. Let \(\sigma_{\min}\) and \(\sigma_{\max}\) be the smallest and largest positive savings among simple cycles with distinct rows and actions, and \(r_*=\min_ir_i\).

Theorem~\ref{thm:universal} gives a fraction for \(k\ge d\) queries. With fewer queries the fraction depends on the instance.

\begin{theorem}[Fractions with few queries]\label{thm:fractions}
At fixed frequencies, querying a uniform \(k\)-subset that contains \(I\) guarantees at least the fraction
\begin{align*}
 &\frac{\binom{k-1}{L-1}}{\binom{m-1}{L-1}}
 \,\frac{(L+1)r_*}{1+Lr_*}\,\frac{\sigma_{\min}}{\sigma_{\max}}
 &&(k\ge L),\\
 &\frac{\binom{k-1}{\bar L-1}}{\binom{m-1}{\bar L-1}}\,\frac{\sigma_{\min}}{\sigma_{\max}}
 &&(k\ge\bar L).
\end{align*}
\end{theorem}
\begin{proof}
Decompose the difference from \(\mu^0\) to a global optimum into sign-compatible cycle transfers of masses \(w_c\). No cycle has negative saving. Removing such a transfer would make the optimal joint law cheaper while keeping the offer law and the action frequencies. Discard neutral cycles. The saving of a cycle of length \(\ell\) is recovered with the factor \(\binom{m-\ell}{k-\ell}/\binom{m-1}{k-1}\), as in the proof of Theorem~\ref{thm:universal}(a), and this factor decreases with \(\ell\).

For the second bound, the donor rows and donor actions of an improving cycle form a deterministic policy on those rows alone. It supports an improving cycle of length at most \(\bar L\), whose saving is at least \(\sigma_{\min}\) per unit. Every subset containing the rows of this shorter cycle recovers that amount for each unit of \(w_c\), and the recoveries from different cycles add because savings within \(U\) are superadditive in donor mass: the optimal reassignments of two donor masses add up to a feasible one of their sum.

For the first bound, we replace any improving cycle of length greater than \(L\). Extend its donor actions to a deterministic policy on all rows by sampling independent actions from \(P\) on the remaining rows. This policy supports the original improving cycle. It therefore supports a positive cycle of length at most \(L\). Choose one by any fixed ordering. Propose transferring the original mass \(w_c\) along the shorter cycle, and average the proposed transfers over the completion. Keep the original cycles of length at most \(L\). Each replacement retains at least a fraction \(\sigma_{\min}/\sigma_{\max}\) of its original saving per unit mass.

To make the proposals feasible simultaneously, consider any donor entry \((i,a)\). The total donor load from original cycles containing row \(i\) is at most \(r_iP_{ia}\), because any new donor at row \(i\) still uses its original cycle's action there. If an original cycle omits \(i\), a proposal can use donor \((i,a)\) only when its completion chose \(a\), of probability \(P_{ia}\). Every replaced cycle omitting \(i\) uses at least \(L+1\) units of donor mass across other rows per unit of transfer. The sum of their masses is at most \((1-r_i)/(L+1)\). The complete proposal thus loads entry \((i,a)\) by at most \(P_{ia}[r_i+(1-r_i)/(L+1)]\). Scaling all transfers by
\(\min_i r_i/[r_i+(1-r_i)/(L+1)]=(L+1)r_* /(1+Lr_*)\)
ensures donor capacity. Since the transfers keep the offer law and the action frequencies, this suffices for feasibility. Subset averaging now uses only cycles of length at most \(L\), which gives the stated guarantee.
\end{proof}

\paragraph{Rare offers.}
A guarantee between \(L\) and \(\bar L\) must degrade when the offers that lower the threshold become rare. Let \(C_R\) be the cost matrix restricted to the rows \(R\).

\begin{proposition}\label{prop:rare}
Let \(\rho=1-\sum_{i\in R}r_i\) and \(1\le k<L(C_R)\), and let \(f\) be a suboptimal deterministic policy on \(R\) with no improving cycle of length at most \(k\). Every valid \(k\)-query wrapper with fraction \(\gamma\) satisfies \(\gamma\le A_k(f)\sigma_{\max}\rho/G_R(f)\), where \(A_k(f)\) is computed for \(C_R\).
\end{proposition}
\begin{proof}
Fix any labels outside \(R\) and let \(H\) be the wrapper's saving as a function of the labels in \(R\). If \(g\) is optimal for \(C_R\), every improving cycle at \(g\) uses a donor row outside \(R\). The total mass of such cycles is at most \(\rho\), hence \(0\le H(g)\le\sigma_{\max}\rho\). Apply \eqref{eq:extrapolate} on the rows \(R\) and use \(G(f)\ge G_R(f)\).
\end{proof}

For Corollary~\ref{cor:freq}, if \(k\ge\bar L(C)\) use the second bound of Theorem~\ref{thm:fractions}. If \(k<\bar L(C)\), take \(R\) with \(L(C_R)>k\) and laws that are uniform on \(R\) with total mass \(1-\rho\). Then \(G_R(f)\ge\sigma_{\min}(1-\rho)/|R|\), and the bound of Proposition~\ref{prop:rare} tends to zero with \(\rho\). If \(R=[m]\), Theorem~\ref{thm:threshold} already excludes a positive fraction.

For example, let
\[
 C=\begin{pmatrix}1&0&10\\12&1&0\\0&14&1\\0&0&0\end{pmatrix},
 \quad
 r=\left(\tfrac{1-\rho}{3},\tfrac{1-\rho}{3},
          \tfrac{1-\rho}{3},\rho\right).
\]
With actions \((1,2,3)\) the first three rows admit a three-cycle and no improving swap, so \(\bar L(C)=3\). The indifferent fourth row lowers the threshold to \(L(C)=2\): of the 81 deterministic policies, 15 are optimal and 66 have an improving swap. Two queries then guarantee a positive fraction, and its best value is \(\Theta(\rho)\).

\paragraph{Proof of Proposition~\ref{prop:prices}.}
Consider one resource first. A swap between rows \(i,i'\) with actions \(j,j'\) saves \((s_i-s_{i'})(u_j-u_{j'})\). If no swap improves a deterministic policy, larger prices are paired with smaller resource uses throughout, and the policy is optimal by the rearrangement inequality. This applies to every row subset, so \(\bar L(C)\le2\).

For two resources let \(n=m\wedge d\) and \(\phi_i=2\pi i/n\). For \(n=2\) any two rows with a positive swap suffice. For \(n\ge3\) and \(i\in[n]\) set
\[
 u_i=(\cos\phi_i,\sin\phi_i),\qquad s_i=-(\cos(\phi_i+\alpha),\sin(\phi_i+\alpha)).
\]
Consider the policy that assigns action \(i\) to row \(i\). A cycle in which row \(i_h\) receives the action of row \(i_{h+1}\) saves
\[
 \sum_{h=1}^{\ell}\bigl[\cos(\phi_{i_{h+1}}-\phi_{i_h}-\alpha)-\cos\alpha\bigr].
\]
Write \(\phi_{i_{h+1}}-\phi_{i_h}=2\pi\nu_h/n\) with \(\nu_h\in\{1,\ldots,n-1\}\). At \(\alpha=\pi/n\) each term equals \(\cos((2\nu_h-1)\pi/n)-\cos(\pi/n)\le0\), with equality only for \(\nu_h=1\). The increments around a cycle sum to a multiple of \(n\), so all of them equal one only on the full ring. Every cycle with \(\ell<n\) thus has a strictly negative saving at \(\alpha=\pi/n\), and this persists for \(\alpha\) slightly larger. The full ring saves \(n[\cos(2\pi/n-\alpha)-\cos\alpha]\), which is positive for \(\alpha\) slightly above \(\pi/n\). Hence the shortest improving cycle has length \(n\).

If \(m>n\), let the additional rows copy row \(1\) and its action. A cycle uses distinct donor actions, so it contains at most one of these copies and has the same saving as before. If \(d>n\), let the additional actions copy action \(1\) and leave them unused. They are never donors. Finally \(\langle s_i+c,u_j+c'\rangle\) differs from \(\langle s_i,u_j\rangle\) by a function of \(i\) plus a function of \(j\), which cancels in every cycle. Large positive \(c,c'\) make all prices and resource uses positive.

\section{Independent action samples}\label{app:race}

So far one query returned the probabilities of all actions. Here each query returns a fresh independent action from the queried row, and the frequencies of all actions are kept. Then a wrapper needs only a few samples on average, but no cap on their number is enough.

\begin{theorem}[Samples needed for a guaranteed fraction]\label{thm:tail}
Suppose \(C\) allows some attainable saving.
\begin{enumerate}
\item[(a)] There is \(c>0\) depending only on \(C\) and \(r\) such that the following holds for all \(N\ge1\) and \(0<\gamma\le1\). If at every policy a wrapper uses more than \(N\) samples with probability at most \(q\), changes the action frequencies by at most \(\varepsilon\) in total variation, and saves \(S_A(P)\ge\gamma G(P)\), then
\[
 \varepsilon+q\ \ge\ \frac{c\,\gamma^2}{N}.
\]
\item[(b)] Let \(M\) be the number of improving simple cycles of length at most \(\bar L\). A valid wrapper guarantees the fraction \(\sigma_{\min} r_*/(\sigma_{\max}\bar LM\max_ir_i)\) with at most \(2^{\bar L}-1\) samples on average at every policy. It exceeds \(N\) samples with probability at most \((2^{\bar L}-1)/N\). Stopping it at \(N\) samples with a cheapest action keeps the fraction and gives \(\varepsilon\le(2^{\bar L}-1)/N\).
\end{enumerate}
\end{theorem}

In particular, no cap on the samples allows a guaranteed fraction if all frequencies are kept exactly. A mean of three samples suffices whenever \(\bar L=2\), which includes every instance with one resource. For any fixed \(\gamma\) up to the fraction in (b), the smallest worst-case overrun probability is \(\Theta(1/N)\), and so is the smallest change of the frequencies under a cap.

The wrapper in (b) runs a race. It picks an improving cycle at random and continues only if the sampled action of the current offer is the donor of that cycle. After thinning by the offer weights, it samples the other rows repeatedly so that the probability of holding the donor action and winning is the same from every row of the cycle. This probability is at least \(\min_sp_s/\ell\) for donor probabilities \(p_1,\ldots,p_\ell\). A winner passes to the next action of the cycle. Each row moves the same mass, so frequencies are kept. The lower bound compares policies in which one of two rare actions has probability zero or of order \(1/N\), which \(N\) samples cannot distinguish.

\begin{figure}[h]
\centering
\includegraphics[width=3.25in]{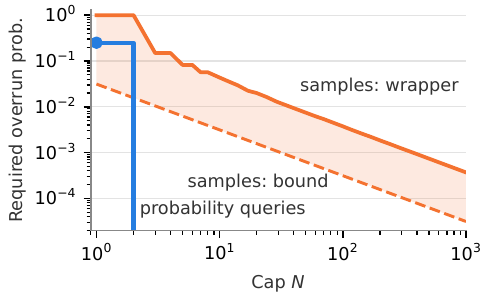}
\caption{How often a run must exceed \(N\) queries to guarantee half of the attainable saving, for two offers and two actions with fixed frequencies. With probability queries the requirement ends at the threshold \(L=2\). With action samples it decays as \(1/N\) and never ends (Theorem~\ref{thm:tail}). The value for one probability query and the lower curve are bounds for every wrapper. The upper curve is an explicit wrapper that uses at most three samples on average.}
\label{fig:tail}
\end{figure}

\begin{proof}[Proof of Theorem~\ref{thm:tail}(a)]
If all differentials \(C_{ij}-C_{ij'}\) were constant across rows, the cost would depend only on the offer law and the action frequencies, and nothing could be saved. So there are actions \(j,j'\) for which \(\chi_i=C_{ij}-C_{ij'}\) varies. Choose consecutive levels \(\chi_\ell<\chi_u\) with one representative row each, and let \(g=\chi_u-\chi_\ell\le2\omega\). Rows at levels up to \(\chi_\ell\) are low and the others are high. Low rows play \(j\) and high rows play \(j'\), except that row \(\ell\) plays \(j'\) with probability \(\alpha\) and row \(u\) plays \(j\) with probability \(\beta\). Then \(G=g\min(r_\ell\alpha,r_u\beta)\).

Let \(x(\alpha,\beta)\) be the probability that the current row is low and the wrapper outputs \(j'\). At \(\beta=0\), high rows can contribute at most their full mass to \(j'\), so the bound on the change of frequencies gives \(x(\alpha,0)\ge r_\ell\alpha-\varepsilon\). At least \(r_\ell\alpha-\varepsilon-q\) of this comes from runs with at most \(N\) samples. Such a run keeps its probability when \(\beta>0\) as long as every sample of row \(u\) shows \(j'\), which multiplies it by at least \(1-N\beta\). Hence
\[
 x(\alpha,\beta)\ge r_\ell\alpha(1-N\beta)-\varepsilon-q .
\]
Charge \(\chi_u\) less for action \(j\), and \(\omega-\max(0,\chi_u)\) more for every action other than \(j\) and \(j'\). At these costs \(j'\) is a best choice for high rows and \(j\) for low rows, where \(j'\) costs at least \(g\) more. So high rows cannot save, and low rows save at most \(g(r_\ell\alpha-x(\alpha,\beta))\). These changes differ by at most \(\omega\) between actions, so changing the action frequencies by \(\varepsilon\) saves at most \(\omega\varepsilon\) more. Thus
\begin{equation}\label{eq:pairs}
 S(\alpha,\beta)\le gN r_\ell\alpha\beta+4\omega(\varepsilon+q).
\end{equation}
Set \(r_\ell\alpha=r_u\beta=\gamma\min(r_\ell,r_u)/(2N)\) and compare with \(\gamma G\). This gives the claim with \(c=g\min(r_\ell,r_u)/(16\omega)\).
\end{proof}

\begin{proof}[Proof of Theorem~\ref{thm:tail}(b)]
Pick one of the \(M\) cycles uniformly, with rows \(i_1,\ldots,i_\ell\), donor actions \(a_1,\ldots,a_\ell\), and \(p_s=P_{i_sa_s}\). Sample the current row. If this row is \(i_h\) and the sampled action is \(a_h\), continue with probability \(\min_sr_{i_s}/r_{i_h}\). Otherwise output the sampled action.

Define coins \(X_1,\ldots,X_\ell\). The first succeeds when a sample of row \(i_1\) is \(a_1\). To flip \(X_s\), flip \(X_{s-1}\). If it succeeds, repeat rounds with a fresh flip of \(X_{s-1}\) and a fresh sample of row \(i_s\) until at least one succeeds, and report whether the row \(i_s\) sample succeeded in the last round. The success probabilities satisfy \(1/x_s=1/x_{s-1}+1/p_s-1\), so
\[
 \frac1{x_\ell}=\sum_{s=1}^{\ell}\frac1{p_s}-(\ell-1),\qquad x_\ell\ge\frac{\min_sp_s}{\ell},
\]
whatever the order of the rows. A run that starts at \(i_h\) already holds the success of its own row. It plays the rounds of stage \(h\) for \(X_{h-1}\) to succeed, and then the later stages. Holding \(a_h\) and winning has probability \(x_\ell\) for every \(h\). A winner outputs \(a_{h+1}\). Every row of the cycle thus moves the same mass \(\min_sr_{i_s}x_\ell/M\), so the frequencies are kept and cost falls.

Decompose an optimal reassignment into improving cycles. The donors of each support an improving cycle of length at most \(\bar L\), to which we assign its mass. The mass assigned to a short cycle is at most \(\max_ir_i\min_sp_s\), because every assigned cycle uses all of its donor entries. Hence \(G\le\sigma_{\max}\max_ir_i\sum\min_sp_s\) over the \(M\) short cycles, while the wrapper saves at least \(\sigma_{\min} r_*/(\bar LM)\) times the same sum. The mean is bounded below, and Markov's inequality bounds the tail.
\end{proof}

\paragraph{Mean number of samples.}
Let \(\nu_s\) be the largest mean number of samples needed to flip \(X_s\), so \(\nu_1=1\). A flip of \(X_s\) starts with a flip of \(X_{s-1}\). With probability \(x_{s-1}\) it enters rounds that cost at most \(\nu_{s-1}+1\) each on average, and the mean number of rounds is \(1/(x_{s-1}+p_s-x_{s-1}p_s)\le1/x_{s-1}\). Hence \(\nu_s\le2\nu_{s-1}+1\), which gives \(\nu_s\le2^s-1\).

A run that starts at row \(i_h\) with \(h\ge2\) holds its donor action with probability \(p_h\) and then plays the rounds of stage \(h\). Their mean number is at most \(1/p_h\), so stage \(h\) adds at most \(\nu_{h-1}+1\le2^{h-1}\) samples on average. Stage \(s>h\) is reached with probability at most \(x_{s-1}\) and adds at most \(2^{s-1}\). A run that starts at \(i_1\) begins with stage two. Together with the first sample, the mean is at most \(1+\sum_{s=2}^{\ell}2^{s-1}=2^\ell-1\). If some \(p_s=0\), the rounds still end because the success already held has positive probability, and \(x_\ell=0\).

Since \(\ell\le\bar L\), the mean is at most \(2^{\bar L}-1\). A direct simulation of cycles of length two to four and an exact evaluation on random instances and policies agree with these formulas.

\paragraph{The example of Figure~\ref{fig:tail}.}
There are two equally likely offers and two actions. Each offer has one action of cost zero and one of cost one, and the free actions differ. Here \(M=1\) and \(\bar L=2\), and the wrapper of Theorem~\ref{thm:tail}(b) guarantees half of the attainable saving. Its largest overrun probability is computed over all policies on a grid and approaches \(1/(eN)\). Specializing the proof of (a) to \(\gamma=1/2\) and exactly kept frequencies gives the lower curve \(1/(32N)\). For one probability query, a linear program over all wrappers on the four deterministic policies gives a smallest overrun probability of \(1/4\).

\section{Language model routers: setup and full results}\label{app:menus}

This appendix describes the experiments of Section~\ref{sec:menus} with language model routers and gives all results with intervals. It also repeats the study on a second task, reading comprehension.

\paragraph{Prices.}
The price snapshot was taken on 23 December 2026. For each model we keep the distinct pairs of positive input and output prices over its listed endpoints. Of the 183 open-weight models retrieved, 65 have at least three pairs. Costs are integer nanodollars, so the thresholds are exact. The token averages of the mathematics task are used for every model. If all output lengths are multiplied by \(1/2\) or \(2\), the number of models with \(\bar L\ge3\) changes from 25 to 29 or 21. On the gpt-oss-20b menu \(\bar L=4\) for mathematics in each of 200 resamples of the 636 training problems, and enumeration of all policies gives \(L=\bar L\). Of its suboptimal deterministic policies, 305 have no improving cycle of length two and 14 none of length at most three. The largest savings missed there are \(2.8\) and \(1.1\%\) of the fee.

With a router that gives probabilities, eight queries at past prices come within \(2\) points of the saving with all eleven offers known (Figure~\ref{fig:menus}b,c). In early observed runs quality moves between problems of different difficulty, and restoring the measured accuracy costs part of the saving.

\paragraph{Inexact scores.}
The features are often estimates. Let \(v_j\) be the true quality of action \(j\) at a request. If a rule respects the constraint on \(b\) at this request and changes its action law by \(\varepsilon\) in total variation, its true mean quality falls by at most
\begin{equation}\label{eq:score}
 \varepsilon\,\min_{\theta\in\Theta}\operatorname{osc}_j\bigl(v_j-\langle\theta,b_j\rangle\bigr),
\end{equation}
where \(\operatorname{osc}\) is maximum minus minimum. This follows because for every \(\theta\in\Theta\) the change of \(\langle\theta,b\rangle\) is nonnegative and the rest of \(v\) has mean change at most its oscillation times \(\varepsilon\). A common shift of all scores or a positive rescaling is free. Keeping quality on average over different requests lacks this protection, since it trades quality between requests on which an action has different value.

\paragraph{Tasks.}
The problems are AIME 1983 to 2024 \citep{aime}, 2025, and 2026 \citep{matharena}, without those that refer to a figure. The 294 from 2016 on are test problems. We add 925 test problems with integer answers from 0 to 999: 827 from the February and November HMMT contests in Omni-MATH \citep{omnimath}, and 98 from MathArena, namely HMMT 2023 to 2026, BRUMO, CMIMC, and SMT 2025. They were added after the comparison between all offers and price only was undecided on the AIME problems alone. The offered actions, routers, prices, and grading were not changed. The 2,500 new problems of the confirmation are a random sample of the problems in DAPO-Math-17k \citep{dapo} with integer answers from 0 to 999. Each action was sampled twice on them. High effort solves \(92.5\%\) of them and low effort \(66.7\%\). In all sets, problems with figures and near-duplicates of others are left out. The eight worked examples are early problems with solutions written by the served model. Reading comprehension uses QuALITY \citep{pang2022}: 1,000 questions from its training file give the scores and 1,000 from its development file are the test. There the actions are three efforts and three amounts of text, the best 600 or 1,800 words of the passage by keyword ranking or the whole passage. Answers are sampled at temperature one, four per problem and action in mathematics and two in reading, up to the context length of the model, and are graded automatically. An action is offered to the routers if no other action is at least as accurate on the training questions and no more expensive at every price, since a dominated action can cost three times as much at the same accuracy \citep{guo2026} (Tables~\ref{tab:actions-maths} and~\ref{tab:actions-reading}).

\paragraph{Routers.}
Qwen3.5-9B, gpt-oss-20b, and gpt-oss-120b are used without training. They score one letter per action at each of the eleven prices, and the assignment of letters is permuted per question and fixed across prices. The trained routers are small networks on a language model embedding of the question and the two log prices. Each has one hidden layer of 64 units and takes the first 32 principal components of the embedding. We train it with AdamW at step size \(0.003\) for 600 steps of 128 questions, and choose the weight decay among \(0.01\), \(0.1\), and \(1\) by five-fold cross-validation on the training questions. The networks maximize accuracy minus \(\lambda\) times the fee in the cost table on the training questions, for three values of \(\lambda\) between the smallest and largest slope of the accuracy--fee frontier. Offers are uniform. The cost of a second query is the router call at the lowest listed price of the router model.

\paragraph{Compute and code.}
The runs of the language models took about 100 hours on nodes with four NVIDIA A100 GPUs. All other computations take about ten minutes on 64 CPU cores. The ancillary files and \url{https://github.com/Honghui-Du/query-limits} contain the code, the prices, the graded answers with their token counts, and the results.

\paragraph{Fees.}
The routers and all rules see one cost table: the prices times the mean input and output tokens of each action on the training questions. The fee of an action on a question is that of the tokens it used there, averaged over its samples. All savings are computed from these fees. In mathematics high effort uses \(1.5\) times as many tokens on the test problems as in the table, and low effort \(0.9\) times. Harder problems use more tokens under every action, and a factor common to all actions of a problem changes no plan that keeps the score of that problem.

\paragraph{Equal accuracy.}
There are ten folds. They are random within each contest group in mathematics and consist of whole passages in reading. In each fold the score of an action is its accuracy on the test questions of the other folds. A rule must keep the mean score of the router plus a margin, which is common to all questions and offers and may be negative. We compute saving and measured accuracy on a grid of margins and interpolate linearly to the margin at which the measured accuracy equals the router's. Brackets are 95\% bootstrap intervals over problems, or over passages in reading. The margin is set again in each resample and the scores are held fixed. Since the errors of cross-validation folds are correlated \citep{du2026}, a second bootstrap with 200 resamples also fits the scores and the slopes of Appendix~\ref{app:answer} again, with all copies of a problem in one fold. The gain of the second query over the first still has an interval above zero for all six routers, on both sets of problems. The mean gain of using the answer (Appendix~\ref{app:answer}) over choosing by price for small and medium \(\lambda\) is \(0.1\) \([-1.0,0.7]\) points on the first problems and \(-0.3\) \([-2.0,2.3]\) on the new ones. Resamples in which no margin on the grid restores the accuracy are left out, at most \(0.7\%\) in mathematics and \(7\%\) in reading. The intervals are wide where an accurate action costs much more than its neighbors, above all in reading, where the accuracies of the actions differ by few points. Savings are in percent of the router's fee (Tables~\ref{tab:savings-maths} and~\ref{tab:savings-reading}). The price-only rule is the cheapest rule that sees the price and not the question and has the router's mean score plus its margin. Table~\ref{tab:earlier} uses the scores from the training questions without a margin. There, accuracy may change and is reported.

\paragraph{Calibration on other problems.}
Here the scores of a rule are the accuracies on all 1,219 problems. Its margin restores the router's accuracy there, with scores from the other folds. The rule then runs once on each of the 2,500 new problems, and the bootstrap resamples these. Two queries save \(9.3\), \(8.3\), and \(2.5\%\) for the trained routers with small, medium, and large \(\lambda\), \(41.9\%\) for Qwen3.5-9B, \(38.3\%\) for gpt-oss-20b, and \(25.0\%\) for gpt-oss-120b. The accuracy changes by \(-0.1\), \(-0.1\), \(0.0\), \(0.4\), \(0.0\), and \(-0.1\) points, and all six intervals contain zero. The second query adds \(1.3\) to \(8.6\) points, with all intervals above zero. Choosing by price alone changes the accuracy by \(-0.6\) to \(0.4\) points, and for large \(\lambda\) the loss of \(0.6\) \([0.2,0.9]\) is clear. In the other direction, from the new problems to the 1,219, two queries change the accuracy by \(-0.6\) to \(0.1\) points, all intervals contain zero, and the second query adds \(1.5\) to \(8.7\) points.

\paragraph{Published routers.}
RouterBench \citep{hu2024} predicts the accuracy of each action and takes the one with the largest prediction minus \(\lambda\) times the cost. We use its two predictors with the published settings: the mean over the 40 nearest training questions in cosine distance, and one network per action with two layers of 100 units, both on the embedding of all-MiniLM-L12-v2. They are fitted to the training questions, see the current costs, and use the three values of \(\lambda\) of the trained routers. RouteLLM \citep{ong2025} releases a classifier that predicts whether a strong model does better than a weak one. We send a question to high effort if this prediction is above its median on the training questions, and to low effort otherwise, at every price.

Table~\ref{tab:published} gives the savings. The second query adds up to \(4.2\) points for the RouterBench routers, more for the networks than for the neighbors, whose choices leave little to save. If their rule sees the mean cost of each action in place of the current one, the second query adds \(0.1\) to \(3.1\) points. With scores and margin fixed on the 1,219 problems, two queries change the accuracy on the new ones by \(-0.5\) \([-1.0,-0.1]\) points for the networks with small \(\lambda\) and by \(-0.4\) to \(0.0\) points for the other five, whose intervals contain zero. RouteLLM's classifier leaves nothing to save when the score of each problem is kept: low effort is the cheapest action, high effort is the only one with the highest score, and neither can be replaced at any price. Choosing by price alone keeps only the mean score and saves \(68\%\).
\begin{center}\begin{minipage}{\linewidth}\centering\captionof{table}{Two routers of RouterBench (neighbors, networks) and RouteLLM on competition mathematics: saving in percent of the router's fee at equal measured accuracy, and the gain of the second query over the first in points, on the 1,219 test problems and on the 2,500 new ones. Fee: \$ per 1,000 problems. Accuracy in percent.}\label{tab:published}\footnotesize\setlength{\tabcolsep}{3.5pt}\begin{tabular}{lrrrrrrrr}\toprule
 & & & \multicolumn{4}{c}{Saving} & \multicolumn{2}{c}{Second query over first}\\\cmidrule(lr){4-7}\cmidrule(lr){8-9}
Router & Fee & Accuracy & 1 query & 2 queries & all 11 & price only & test problems & new problems\\\midrule
Neighbors, small $\lambda$ & 3.64 & 83.0 & 3.2 & 4.4 & 6.5 & 11.4 & 1.2 [1.1, 1.8] & 1.1 [0.6, 2.2]\\
Neighbors, medium $\lambda$ & 1.91 & 77.3 & 0.9 & 0.9 & 1.1 & 2.9 & 0.0 [$-$0.2, 0.9] & 0.4 [0.2, 1.4]\\
Neighbors, large $\lambda$ & 0.89 & 64.7 & $-$0.7 & $-$0.3 & 0.3 & 4.9 & 0.4 [0.1, 1.4] & 0.3 [0.1, 2.0]\\
Networks, small $\lambda$ & 3.53 & 78.1 & 7.0 & 10.1 & 14.2 & 42.4 & 3.1 [2.2, 4.5] & 3.8 [3.0, 4.7]\\
Networks, medium $\lambda$ & 1.98 & 72.9 & 4.0 & 8.2 & 13.3 & 27.9 & 4.2 [3.6, 6.4] & 4.1 [2.9, 6.5]\\
Networks, large $\lambda$ & 0.95 & 62.5 & 0.4 & 1.8 & 4.3 & 20.7 & 1.4 [1.2, 3.9] & 1.0 [0.7, 3.7]\\
RouteLLM & 2.97 & 66.0 & 0.0 & 0.0 & 0.0 & 68.2 & 0.0 [0.0, 0.0] & 0.0 [0.0, 0.0]\\
\bottomrule\end{tabular}\end{minipage}\end{center}

\paragraph{Other offer laws.}
The listed prices are taken as equally likely above. We drew 30 random offer laws from symmetric Dirichlet distributions with parameters \(0.3\), \(1\), and \(3\), ten from each. The second query adds a saving under all of them, for the six routers and for both served models, between \(0.5\) and \(8.8\) points. The median over the laws is \(1.0\) to \(5.7\) points with the prices of gpt-oss-20b and \(1.2\) to \(5.5\) with those of gpt-oss-120b. Uneven laws leave less price variation to use, so these values are mostly below those at the uniform law.

\paragraph{Knowledge of the question.}
Replacing the router's probabilities at each offer by their average over all questions keeps its frequencies and discards what it knows about the question. In mathematics the accuracy falls by \(0.8\), \(0.4\), and \(0.9\) points for the trained routers with small, medium, and large \(\lambda\), and changes by at most \(0.4\) points for the untrained ones. In reading it changes by at most \(0.8\) points for every router. For small \(\lambda\) it falls by \(2.0\) points on AIME and by \(0.4\) on the other contests. Table~\ref{tab:paired} splits the paired comparisons by source.

\paragraph{A second served model.}
We repeated the study in mathematics with gpt-oss-120b as the served model and its own 16 price pairs. Problems, prompts, actions, routers, training, and analysis are the same, and the plan was written down before any answer was sampled. High effort solves \(91.2\%\) of the 1,219 test problems and low effort \(59.8\%\), at a tenth of the cost. Medium effort with worked examples is the dominated action here. The other five are offered, and \(\bar L=5\). Table~\ref{tab:second} gives the savings. The second query adds \(2.7\) \([1.7,3.6]\), \(1.8\) \([1.3,2.5]\), and \(1.6\) \([1.3,1.8]\) points for the trained routers with small, medium, and large \(\lambda\), \(5.0\) \([4.2,5.8]\) for Qwen3.5-9B, \(5.4\) \([4.9,6.1]\) for gpt-oss-20b, and \(8.1\) \([7.3,8.9]\) for gpt-oss-120b. Using the answer together with the price (Appendix~\ref{app:answer}) gains \(1.2\) \([-0.6,3.3]\) points over choosing by price alone for the trained router with small \(\lambda\), and at most \(0.2\) points for the other routers, with intervals that contain zero.
\begin{center}\begin{minipage}{\linewidth}\centering\captionof{table}{Competition mathematics: measured actions of gpt-oss-20b, mean tokens and fee per answer on the training questions over the 11 prices, and accuracy. An action that is not offered is dominated on the training questions.}\label{tab:actions-maths}\small\begin{tabular}{lrrrrrrl}\toprule
Action & Input & Output & Fee & \multicolumn{3}{c}{Accuracy (\%)} & \\
\cmidrule(lr){5-7}
 & tokens & tokens & (\$/1000) & before 2016 & AIME 2016+ & other contests & Offered\\\midrule
Low effort, no examples & 191 & 1,516 & 0.315 & 58.7 & 37.9 & 48.6 & yes\\
Medium effort, no examples & 191 & 6,435 & 1.298 & 88.2 & 78.7 & 76.1 & yes\\
High effort, no examples & 191 & 20,302 & 4.067 & 95.9 & 93.2 & 86.4 & yes\\
Low effort, eight worked examples & 4,981 & 1,536 & 0.628 & 57.2 & 36.6 & -- & no\\
Medium effort, eight worked examples & 4,981 & 4,859 & 1.292 & 81.7 & 69.0 & 68.8 & yes\\
High effort, eight worked examples & 4,981 & 16,883 & 3.693 & 94.8 & 88.8 & 83.5 & yes\\
\bottomrule\end{tabular}\end{minipage}\end{center}
\begin{center}\begin{minipage}{\linewidth}\centering\captionof{table}{Reading comprehension: measured actions of gpt-oss-20b, mean tokens and fee per answer on the training questions over the 11 prices, and accuracy.}\label{tab:actions-reading}\small\begin{tabular}{lrrrrrl}\toprule
Action & Input & Output & Fee & \multicolumn{2}{c}{Accuracy (\%)} & \\
\cmidrule(lr){5-6}
 & tokens & tokens & (\$/1000) & training & test & Offered\\\midrule
Low effort, best 600 words & 841 & 102 & 0.075 & 59.7 & 59.8 & yes\\
Medium effort, best 600 words & 841 & 602 & 0.174 & 64.1 & 61.8 & yes\\
High effort, best 600 words & 841 & 3,816 & 0.816 & 64.8 & 62.4 & no\\
Low effort, best 1800 words & 2,381 & 99 & 0.173 & 66.1 & 68.0 & yes\\
Medium effort, best 1800 words & 2,381 & 565 & 0.266 & 69.3 & 70.8 & yes\\
High effort, best 1800 words & 2,381 & 4,044 & 0.961 & 71.4 & 72.4 & no\\
Low effort, whole article & 5,326 & 106 & 0.364 & 69.0 & 70.5 & no\\
Medium effort, whole article & 5,326 & 631 & 0.469 & 72.0 & 75.0 & yes\\
High effort, whole article & 5,326 & 4,271 & 1.196 & 74.2 & 76.7 & yes\\
\bottomrule\end{tabular}\end{minipage}\end{center}
\begin{center}\begin{minipage}{\linewidth}\centering\captionof{table}{Competition mathematics: saving in percent of the router's fee, before the cost of queries. Brackets are 95\% bootstrap intervals. The last two columns keep the frequency of every action of each question instead of its score.}\label{tab:savings-maths}\footnotesize\setlength{\tabcolsep}{3.5pt}\begin{tabular}{lrrrrrr}\toprule
 & \multicolumn{4}{c}{Saving at equal measured accuracy} & \multicolumn{2}{c}{Frequencies kept}\\\cmidrule(lr){2-5}\cmidrule(lr){6-7}
 & 1 query & 2 queries & all 11 & price only & 2 queries & all 11\\\midrule
\multicolumn{7}{l}{\emph{Router gives probabilities}}\\
Trained, small $\lambda$ & 5.0 [2.7, 7.6] & 9.5 [7.1, 12.2] & 13.9 [11.3, 16.7] & 22.8 [18.9, 26.5] & 3.3 & 6.8\\
Trained, medium $\lambda$ & 4.6 [$-$0.1, 7.5] & 6.5 [3.0, 9.2] & 8.6 [5.9, 11.1] & 10.3 [7.0, 13.5] & 1.6 & 3.5\\
Trained, large $\lambda$ & 1.1 [1.0, 1.2] & 2.6 [2.4, 2.8] & 4.9 [4.6, 5.2] & 17.0 [14.8, 19.1] & 1.9 & 4.5\\
Qwen3.5-9B & 36.2 [32.0, 40.0] & 40.5 [36.8, 43.7] & 44.0 [40.7, 47.0] & 48.7 [45.3, 51.2] & 15.0 & 26.6\\
gpt-oss-20b & 30.7 [27.1, 33.9] & 36.0 [32.9, 38.9] & 40.8 [37.9, 43.6] & 43.5 [40.8, 46.0] & 15.0 & 26.9\\
gpt-oss-120b & 16.5 [12.2, 21.5] & 25.5 [21.3, 30.5] & 32.8 [28.9, 37.5] & 51.4 [47.7, 54.6] & 9.3 & 18.2\\
\multicolumn{7}{l}{\emph{Router commits to one action}}\\
Trained, small $\lambda$ & 3.8 [1.1, 6.2] & 5.1 [2.4, 8.0] & 6.9 [4.0, 10.5] & 21.6 [16.1, 26.6] & 0.0 & 0.1\\
Trained, medium $\lambda$ & 2.2 [$-$4.3, 4.6] & 3.3 [$-$1.4, 5.7] & 4.7 [1.2, 7.4] & 6.5 [2.6, 10.2] & 0.0 & 0.0\\
Trained, large $\lambda$ & 0.0 [0.0, 0.0] & 0.0 [0.0, 0.0] & 0.3 [0.2, 0.4] & 13.5 [10.6, 16.1] & 0.0 & 0.3\\
Qwen3.5-9B & 2.4 [$-$2.0, 5.9] & 7.0 [2.8, 11.1] & 13.4 [9.2, 18.4] & 34.3 [28.9, 39.2] & 2.0 & 4.9\\
gpt-oss-20b & 1.5 [$-$6.4, 6.4] & 9.2 [3.0, 14.0] & 18.0 [12.9, 22.5] & 29.3 [25.2, 33.3] & 3.0 & 7.1\\
gpt-oss-120b & 3.5 [$-$1.3, 8.2] & 13.2 [8.8, 18.4] & 22.8 [18.4, 28.3] & 51.3 [47.3, 55.0] & 4.5 & 10.4\\
\bottomrule\end{tabular}\end{minipage}\end{center}
\begin{center}\begin{minipage}{\linewidth}\centering\captionof{table}{Reading comprehension: saving in percent of the router's fee, before the cost of queries. Brackets are 95\% bootstrap intervals. The last two columns keep the frequency of every action of each question instead of its score.}\label{tab:savings-reading}\footnotesize\setlength{\tabcolsep}{3.5pt}\begin{tabular}{lrrrrrr}\toprule
 & \multicolumn{4}{c}{Saving at equal measured accuracy} & \multicolumn{2}{c}{Frequencies kept}\\\cmidrule(lr){2-5}\cmidrule(lr){6-7}
 & 1 query & 2 queries & all 11 & price only & 2 queries & all 11\\\midrule
\multicolumn{7}{l}{\emph{Router gives probabilities}}\\
Trained, small $\lambda$ & 8.5 [$-$15.8, 26.2] & 11.5 [$-$13.0, 29.9] & 15.2 [$-$10.1, 34.4] & 37.8 [$-$15.3, 49.2] & 7.7 & 15.5\\
Trained, medium $\lambda$ & 5.5 [$-$25.5, 20.7] & 17.8 [$-$3.0, 30.8] & 26.5 [3.9, 36.0] & 35.8 [23.2, 44.3] & 7.4 & 14.2\\
Trained, large $\lambda$ & 13.9 [8.0, 19.7] & 20.8 [16.6, 25.5] & 24.9 [21.1, 29.2] & 30.0 [25.7, 34.2] & 5.8 & 11.3\\
Qwen3.5-9B & 46.6 [34.6, 54.4] & 51.6 [44.2, 56.9] & 57.0 [50.8, 61.9] & 57.2 [53.1, 62.5] & 23.2 & 39.6\\
gpt-oss-20b & 39.1 [31.0, 44.7] & 47.6 [40.8, 51.9] & 53.0 [47.2, 56.8] & 58.6 [51.4, 64.4] & 19.9 & 33.8\\
gpt-oss-120b & 13.0 [$-$11.8, 26.1] & 16.7 [$-$8.5, 30.7] & 21.5 [$-$6.9, 39.1] & 39.2 [24.2, 46.9] & 11.9 & 23.2\\
\multicolumn{7}{l}{\emph{Router commits to one action}}\\
Trained, small $\lambda$ & $-$18.2 [$-$46.9, 3.2] & $-$10.1 [$-$45.8, 9.1] & $-$6.5 [$-$46.2, 16.5] & 17.6 [$-$41.1, 47.4] & 0.0 & 0.0\\
Trained, medium $\lambda$ & $-$10.1 [$-$46.9, 9.4] & 6.4 [$-$22.6, 19.6] & 12.1 [$-$13.8, 31.4] & 37.5 [24.6, 47.7] & 0.0 & 0.0\\
Trained, large $\lambda$ & 8.5 [$-$4.7, 16.3] & 13.3 [4.9, 20.0] & 17.8 [11.6, 23.7] & 26.1 [20.3, 31.3] & 0.0 & 0.0\\
Qwen3.5-9B & 2.9 [$-$15.2, 21.6] & 12.7 [$-$4.4, 33.2] & 25.2 [11.0, 44.3] & 58.4 [49.4, 67.1] & 4.3 & 9.1\\
gpt-oss-20b & 11.0 [$-$14.3, 32.2] & 20.6 [0.5, 39.5] & 29.5 [12.6, 44.1] & 52.5 [40.9, 58.0] & 3.2 & 6.5\\
gpt-oss-120b & $-$26.2 [$-$67.7, 2.4] & $-$12.9 [$-$51.9, 13.5] & 5.9 [$-$36.3, 27.9] & 28.7 [9.7, 41.2] & 4.8 & 11.4\\
\bottomrule\end{tabular}\end{minipage}\end{center}
\begin{center}\begin{minipage}{\linewidth}\centering\captionof{table}{Scores from the training questions and no margin: saving and change of accuracy, both in percent, for routers that give probabilities.}\label{tab:earlier}\footnotesize\setlength{\tabcolsep}{4pt}\begin{tabular}{lrrrrrr}\toprule
 & \multicolumn{2}{c}{1 query} & \multicolumn{2}{c}{2 queries} & \multicolumn{2}{c}{Price only}\\\cmidrule(lr){2-3}\cmidrule(lr){4-5}\cmidrule(lr){6-7}
 & saving & accuracy change & saving & accuracy change & saving & accuracy change\\\midrule
\multicolumn{7}{l}{\emph{Competition mathematics}}\\
Trained, small $\lambda$ & 0.9 & $-$0.4 [$-$0.7, $-$0.1] & 5.0 & $-$0.1 [$-$0.2, 0.1] & 26.3 & $-$0.9 [$-$1.4, $-$0.4]\\
Trained, medium $\lambda$ & 2.6 & 0.1 [$-$0.1, 0.3] & 4.3 & 0.1 [$-$0.2, 0.3] & 12.7 & $-$0.5 [$-$0.9, $-$0.1]\\
Trained, large $\lambda$ & 1.1 & 0.0 [0.0, 0.0] & 2.7 & 0.0 [0.0, 0.0] & 20.8 & $-$0.9 [$-$1.4, $-$0.4]\\
Qwen3.5-9B & 40.5 & $-$0.9 [$-$1.5, $-$0.3] & 43.9 & $-$0.9 [$-$1.5, $-$0.3] & 52.1 & $-$1.3 [$-$2.1, $-$0.5]\\
gpt-oss-20b & 32.0 & $-$0.3 [$-$0.9, 0.3] & 37.0 & $-$0.3 [$-$0.9, 0.3] & 44.2 & $-$0.2 [$-$1.0, 0.4]\\
gpt-oss-120b & 16.1 & $-$0.5 [$-$1.0, 0.0] & 24.9 & $-$0.4 [$-$0.9, 0.2] & 53.3 & $-$0.7 [$-$1.8, 0.4]\\
\multicolumn{7}{l}{\emph{Reading comprehension}}\\
Trained, small $\lambda$ & 13.8 & 0.4 [$-$0.3, 1.2] & 18.3 & 0.2 [$-$0.4, 0.9] & 37.7 & 0.0 [$-$1.0, 0.8]\\
Trained, medium $\lambda$ & 10.6 & 0.5 [$-$0.5, 1.6] & 16.3 & 0.5 [$-$0.3, 1.3] & 27.3 & 0.9 [0.0, 1.8]\\
Trained, large $\lambda$ & 9.0 & 0.5 [0.0, 1.1] & 15.5 & 0.7 [0.2, 1.3] & 25.1 & 1.0 [0.2, 1.8]\\
Qwen3.5-9B & 44.1 & 0.8 [$-$0.7, 2.3] & 48.9 & 0.6 [$-$0.3, 1.6] & 55.5 & 0.3 [$-$0.3, 1.0]\\
gpt-oss-20b & 34.2 & 1.2 [0.2, 2.3] & 41.2 & 1.2 [0.3, 2.1] & 51.1 & 1.6 [0.3, 2.7]\\
gpt-oss-120b & 20.5 & 0.1 [$-$0.6, 0.8] & 27.5 & $-$0.1 [$-$0.8, 0.5] & 42.2 & $-$0.5 [$-$1.4, 0.5]\\
\bottomrule\end{tabular}\end{minipage}\end{center}
\begin{center}\begin{minipage}{\linewidth}\centering\captionof{table}{Paired differences of savings in points, for routers that give probabilities, by source of the questions. ``Price and answer'' is the rule of Appendix~\ref{app:answer}.}\label{tab:paired}\scriptsize\setlength{\tabcolsep}{3.5pt}\begin{tabular}{lrrrrr}\toprule
 & Mathematics & AIME & Other contests & New problems & Reading\\\midrule
\multicolumn{6}{l}{\emph{Second query over first}}\\
Trained, small $\lambda$ & 4.5 [4.2, 4.8] & 4.5 [3.9, 5.1] & 4.5 [4.2, 4.9] & 4.7 [4.5, 5.1] & 3.0 [$-$0.1, 7.3]\\
Trained, medium $\lambda$ & 1.9 [1.6, 3.1] & 1.4 [1.1, 3.1] & 2.0 [1.7, 3.5] & 1.9 [1.7, 3.6] & 12.3 [4.0, 26.1]\\
Trained, large $\lambda$ & 1.5 [1.4, 1.6] & 1.0 [0.9, 1.2] & 1.7 [1.6, 1.8] & 1.3 [1.3, 1.4] & 7.0 [5.1, 9.8]\\
Qwen3.5-9B & 4.3 [3.7, 4.8] & 5.1 [4.1, 6.2] & 4.0 [3.3, 4.6] & 3.7 [3.0, 4.4] & 5.0 [1.8, 11.3]\\
gpt-oss-20b & 5.3 [4.7, 5.9] & 4.8 [4.0, 5.8] & 5.5 [4.8, 6.3] & 4.7 [4.0, 5.5] & 8.5 [6.3, 11.4]\\
gpt-oss-120b & 9.0 [8.5, 9.5] & 8.3 [7.2, 9.5] & 9.2 [8.6, 9.8] & 8.2 [7.6, 8.8] & 3.7 [$-$5.6, 11.6]\\
\multicolumn{6}{l}{\emph{All 11 offers minus price only}}\\
Trained, small $\lambda$ & $-$8.9 [$-$12.5, $-$5.5] & $-$5.3 [$-$10.8, 1.9] & $-$10.5 [$-$14.6, $-$6.4] & $-$9.9 [$-$14.9, $-$4.6] & $-$22.6 [$-$38.1, 15.0]\\
Trained, medium $\lambda$ & $-$1.7 [$-$3.5, 0.0] & 0.3 [$-$2.5, 3.3] & $-$2.1 [$-$4.3, $-$0.2] & $-$5.5 [$-$7.6, $-$3.4] & $-$9.3 [$-$21.2, $-$4.9]\\
Trained, large $\lambda$ & $-$12.1 [$-$14.3, $-$9.6] & $-$15.9 [$-$20.4, $-$11.0] & $-$10.4 [$-$13.2, $-$7.3] & $-$12.2 [$-$14.5, $-$9.6] & $-$5.2 [$-$8.2, $-$2.0]\\
Qwen3.5-9B & $-$4.7 [$-$6.1, $-$3.1] & $-$5.9 [$-$9.3, $-$2.7] & $-$4.3 [$-$5.7, $-$2.7] & $-$5.0 [$-$7.1, $-$3.3] & $-$0.2 [$-$4.4, 2.9]\\
gpt-oss-20b & $-$2.7 [$-$3.9, $-$1.3] & $-$0.8 [$-$3.2, 1.5] & $-$3.3 [$-$4.9, $-$1.8] & $-$3.2 [$-$4.9, $-$1.8] & $-$5.7 [$-$9.3, $-$1.8]\\
gpt-oss-120b & $-$18.6 [$-$21.9, $-$15.1] & $-$21.0 [$-$28.5, $-$13.9] & $-$17.3 [$-$21.3, $-$13.5] & $-$23.3 [$-$29.2, $-$17.9] & $-$17.7 [$-$37.8, $-$4.7]\\
\multicolumn{6}{l}{\emph{Price and answer minus price only}}\\
Trained, small $\lambda$ & $-$0.1 [$-$0.5, 0.3] & $-$0.9 [$-$4.6, 3.0] & $-$0.3 [$-$0.8, 0.0] & $-$0.3 [$-$3.0, 2.4] & $-$0.3 [$-$11.4, 13.5]\\
Trained, medium $\lambda$ & 0.3 [$-$0.6, 1.1] & 1.1 [$-$0.2, 2.9] & $-$0.1 [$-$1.2, 1.0] & $-$0.2 [$-$0.7, 0.3] & $-$0.6 [$-$2.9, 1.9]\\
Trained, large $\lambda$ & 0.4 [$-$0.1, 1.0] & 0.5 [$-$0.7, 2.2] & $-$0.1 [$-$0.5, 0.5] & 0.0 [$-$0.8, 0.8] & 0.1 [$-$1.5, 1.1]\\
Qwen3.5-9B & 0.0 [$-$0.3, 0.4] & $-$0.8 [$-$1.4, 0.4] & $-$0.2 [$-$0.6, 0.3] & $-$0.3 [$-$0.6, $-$0.1] & $-$1.2 [$-$4.4, 1.0]\\
gpt-oss-20b & 0.4 [$-$0.3, 1.1] & 1.1 [$-$0.7, 2.9] & $-$0.4 [$-$0.9, 0.3] & $-$0.1 [$-$0.6, 0.3] & 0.8 [$-$1.6, 1.8]\\
gpt-oss-120b & 0.0 [$-$0.4, 0.4] & $-$0.2 [$-$1.3, 0.6] & $-$0.1 [$-$0.6, 0.3] & 0.0 [$-$0.3, 0.2] & $-$3.1 [$-$5.8, $-$0.8]\\
\bottomrule\end{tabular}\end{minipage}\end{center}

\begin{center}\begin{minipage}{\linewidth}\centering
\captionof{table}{Competition mathematics with gpt-oss-120b as the served model: saving in percent of the router's fee at equal measured accuracy, as in Table~\ref{tab:main}.}\label{tab:second}
\small
\setlength{\tabcolsep}{6pt}\begin{tabular}{lrrrrrrr}\toprule
 & Fee & Accuracy & \multicolumn{5}{c}{Saving in \% of the fee}\\\cmidrule(lr){4-8}
Router & (\$/1,000) & (\%) & 1 query & 2 queries & second query adds & all 16 & price only\\\midrule
\multicolumn{8}{l}{\emph{A query returns the action probabilities}}\\
Trained, small $\lambda$ & 4.92 & 87.1 & 1.8 & 4.5 (4.4) & \textbf{2.7} [1.7, 3.6] & 6.8 (5.6) & 11.4\\
Trained, medium $\lambda$ & 3.05 & 81.9 & 2.8 & 4.6 (4.4) & \textbf{1.8} [1.3, 2.5] & 6.2 (4.3) & 18.5\\
Trained, large $\lambda$ & 1.39 & 69.7 & 0.0 & 1.6 (1.3) & \textbf{1.6} [1.3, 1.8] & 3.6 ($-$0.5) & 21.8\\
Qwen3.5-9B & 3.95 & 80.0 & 33.0 & 38.0 (37.7) & \textbf{5.0} [4.2, 5.8] & 42.1 (37.7) & 44.1\\
gpt-oss-20b & 3.26 & 77.3 & 31.2 & 36.6 (36.4) & \textbf{5.4} [4.9, 6.1] & 41.2 (38.8) & 42.8\\
gpt-oss-120b & 4.11 & 79.4 & 19.3 & 27.5 (27.2) & \textbf{8.1} [7.3, 8.9] & 35.3 (31.8) & 48.4\\
\midrule
\multicolumn{8}{l}{\emph{A query returns the most likely action, which the router always takes}}\\
Trained, small $\lambda$ & 5.01 & 87.4 & 0.3 & 0.5 (0.4) & 0.2 [$-$0.2, 0.8] & 0.6 ($-$0.6) & 9.8\\
Trained, medium $\lambda$ & 2.90 & 81.8 & 0.0 & $-$0.1 ($-$0.2) & $-$0.1 [$-$0.5, 0.2] & $-$0.5 ($-$2.4) & 14.8\\
Trained, large $\lambda$ & 1.39 & 69.8 & 0.0 & 0.0 ($-$0.3) & 0.0 [$-$0.3, 0.2] & 0.4 ($-$3.7) & 21.1\\
Qwen3.5-9B & 3.93 & 82.3 & 0.0 & 3.0 (2.7) & \textbf{3.0} [1.9, 4.2] & 7.5 (3.1) & 35.1\\
gpt-oss-20b & 2.76 & 77.8 & $-$0.3 & 7.0 (6.8) & \textbf{7.3} [6.0, 9.3] & 17.0 (14.1) & 30.5\\
gpt-oss-120b & 4.02 & 78.9 & 3.3 & 14.5 (14.3) & \textbf{11.2} [9.4, 12.9] & 26.9 (23.4) & 49.1\\
\bottomrule\end{tabular}

\end{minipage}\end{center}

\section{When the answer is worth using}\label{app:answer}

For a stream of requests the rule of Section~\ref{sec:pool} tends to one that chooses by price and never looks at the request. When should a wrapper look at the policy's answer? A random request \(X\) has a true quality \(v_j\) for each action \(j\) and a cost \(\Gamma_{ij}\) of action \(j\) at offer \(i\). Their means over requests are \(\bar v_j\) and \(C_{ij}\), and quality is kept on average over requests, as when a language model labels a corpus \citep{huang2026}. At offer \(i\) the wrapper sees a signal \(Z_i\) about \(X\), such as the answer to the one query at its own offer or the confidence of a model \citep{lin2026}. The offer is independent of \(X\). Let \(w_{ij}(z)=\E[v_j\mid Z_i=z]\) and \(u_{ij}(z)=\E[\Gamma_{ij}\mid Z_i=z]\). A price-only rule \(q\) uses action \(j\) with probability \(q_{ij}\) at offer \(i\).

\begin{theorem}[Value of an answer]\label{thm:answer}
Let \(q\) be a cheapest price-only rule with mean quality at least \(V\), where \(V<\max_j\bar v_j\), and suppose that lowering \(V\) lowers its cost.
\begin{enumerate}
\item[(a)] No rule that also uses the signal is cheaper at mean quality at least \(V\) if and only if there is \(\theta\ge0\) such that for every \(i\) and almost every \(z\), every action with \(q_{ij}>0\) minimizes \(u_{ij}(z)-\theta w_{ij}(z)\). This holds if the signal scales all differences between actions alike: for every \(i\) there is a function \(\sigma_i\ge0\) with
\[
 w_{ij}-w_{ij'}=\sigma_i\,(\bar v_j-\bar v_{j'}),\qquad u_{ij}-u_{ij'}=\sigma_i\,(C_{ij}-C_{ij'})
\]
for all \(j,j'\), almost surely at \(Z_i\).
\item[(b)] Suppose \(q\) mixes at offer \(i\) two actions with \(C_{ij}<C_{ij'}\), and let \(\theta=(C_{ij'}-C_{ij})/(\bar v_{j'}-\bar v_j)\). The net gain
\[
 N=\theta\,(v_{j'}-v_j)-(\Gamma_{ij'}-\Gamma_{ij})
\]
has mean zero. If \(\E[N\mid Z_i]\) is not almost surely zero, some rule that uses the signal is strictly cheaper. Raise \(q_{ij'}\) by \(h(Z_i)-\delta\) and lower \(q_{ij}\) by the same amount, where \(h\) is small and has mean zero, for example a small multiple of \(\E[N\mid Z_i]\), truncated and centered again if needed. For the \(\delta\) that restores the quality the saving is \(r_i\operatorname{Cov}(h(Z_i),N)\).
\end{enumerate}
Except for finitely many \(V\), such a mixture exists.
\end{theorem}

\begin{proof}
The least cost with the signal is a convex function of \(V\), finite near \(V\) since \(V<\max_j\bar v_j\). It has a subgradient \(\theta\ge0\), and a rule of quality \(V\) is optimal exactly if at every offer and almost every signal it uses only minimizers of \(u_{ij}(Z_i)-\theta w_{ij}(Z_i)\). By assumption \(q\) has quality exactly \(V\), with or without the signal, which gives the equivalence in (a). Without the signal the same argument gives a multiplier \(\theta>0\) such that every action with \(q_{ij}>0\) minimizes \(C_{ij}-\theta\bar v_j\). If the signal scales all differences by \(\sigma_i\ge0\), these actions still minimize \(u_{ij}-\theta w_{ij}\). In (b) both actions minimize \(C_{ij}-\theta\bar v_j\) for this multiplier, so \(\bar v_{j'}>\bar v_j\), \(\theta\) is the stated ratio, and \(N\) has mean zero. If \(q\) were optimal with the signal, both actions would minimize \(u_{ij}(Z_i)-\theta'w_{ij}(Z_i)\) almost surely for some \(\theta'\). Taking means gives \(\theta'=\theta\), so \(\E[N\mid Z_i]=0\) almost surely. For the last claim, \(h\) raises quality by \(r_i\operatorname{Cov}(h,v_{j'}-v_j)\) and cost by \(r_i\operatorname{Cov}(h,\Gamma_{ij'}-\Gamma_{ij})\). Then \(\delta\) lowers cost by \(\theta\) per unit of quality. Deterministic price-only rules have finitely many qualities. For any other \(V\) the rule mixes actions of different quality at some offer, and these have different costs since \(\theta>0\).
\end{proof}

In general, choosing by price must flip a coin at some offer, and an answer that predicts the net gain replaces it. The best rule takes \(\arg\min_j\,(u_{ij}(Z_i)-\theta w_{ij}(Z_i))\) at every offer and needs one query per request. An answer that only predicts how difficult a request is has no value if difficulty scales the gain from a better action and its extra cost alike.

\paragraph{Experiment.}
On the competition problems of Section~\ref{sec:menus} we query each problem once, at its own offer, and use the mean score of the answer as the signal. For each action, linear fits on the other folds predict from this signal its accuracy and its fee relative to the cost table. The rule minimizes the predicted fee minus \(\theta\) times the predicted accuracy.

The trained routers do recognize hard problems. The predicted gain of high over low effort varies between problems with a standard deviation of \(4\) to \(7\) points for them, and of \(1\) to \(2\) points for the language models. But hard problems also use more tokens. We split the problems by whether low and medium effort solve at least four fifths of their first samples, and measure on the other samples. On the 404 easy problems high effort gains \(13\) points over low effort and uses \(10{,}000\) more output tokens. On the 815 others it gains \(55\) points and uses \(39{,}000\) more. Both are about four times as large, close to the case of Theorem~\ref{thm:answer}(a) in which the answer has no value. The measured gain over choosing by price alone lies between \(-0.1\) and \(0.4\) points for the six routers, and all intervals contain zero.

\paragraph{Fixed and variable fees.}
Suppose instead that every problem is billed at the mean tokens of the action, as with a fixed fee per call. Then only the gain in accuracy varies, and the rule that predicts it saves \(1.8\) \([0.7,2.9]\) points more than choosing by price, on average over the trained routers with small and medium \(\lambda\). We designed the rule with this billing on these problems. We then fixed the rule, the code, and the test before we sampled answers to 2,500 new problems from another collection. There the gain is \(2.0\) \([0.4,3.9]\) points. When the same rule is billed by the tokens of each problem, it loses \(1.8\) \([0.0,3.4]\) points against choosing by price. The rule that also predicts the fee is level with it, at \(-0.3\) \([-1.6,1.1]\). On the new problems high effort gains \(14\) points for \(8{,}700\) more tokens on the 1,603 easy problems, and \(46\) points for \(35{,}000\) more on the others. So this answer pays where a request has the same fee whatever its difficulty, and not where the fee grows with it.

The second query again saves more than the first alone for all six routers on the new problems, by \(1.3\) to \(8.2\) points. On reading comprehension the answers predict almost nothing about the gain from more effort, and using them does not clearly improve on choosing by price for any of the six routers.

\paragraph{Routers that know the problem.}
Theorem~\ref{thm:answer} asks for an answer that predicts the net gain, that is the gain in accuracy and the extra fee together. We change the trained routers in two ways. The network also reads one earlier run of every action on the same problem: whether it was solved, and the logarithm of the output tokens. And its reward is the accuracy minus \(\lambda\) times the fee at the tokens of the problem itself instead of the mean tokens. Network, prices, \(\lambda\), and training are otherwise the same. Every run of a problem serves once as the earlier one, the other runs measure accuracy and fee, and we report the mean. The earlier runs are not charged. We explored this on the 1,219 test problems and then fixed the routers, the code, and the four comparisons at medium and large \(\lambda\) before the evaluation on the 2,500 new problems.

All four are above zero (Table~\ref{tab:informed}). With two other training seeds they lie between \(6.2\) and \(7.8\) points for medium \(\lambda\) and between \(10.8\) and \(27.6\) for large \(\lambda\). Neither change alone is enough. A router that knows the earlier run but prices every problem at the mean tokens sends hard problems to more effort without counting the tokens that they use there, and choosing by price then saves \(11\) to \(33\) points more than all eleven offers. With the fee of each problem but no earlier run, all eleven offers save \(1\) to \(7\) points less than price alone, and the answer adds nothing to the price. With gpt-oss-120b as the served model the gains are smaller, \(1.4\) to \(2.9\) points for medium and large \(\lambda\), and three of the four intervals are above zero. The second query adds \(3.9\), \(2.1\), and \(0.9\) points on the new problems for small, medium, and large \(\lambda\).
\begin{center}\begin{minipage}{\linewidth}\centering\captionof{table}{Routers that know the problem: saving in percent of the router's fee at equal measured accuracy, and paired differences to choosing by price alone in points. Fee: \$ per 1,000 problems. Accuracy in percent. Both are measured on runs that the router has not seen. All offers are 11, and 16 for gpt-oss-120b. ``Own fee'' and ``mean fee'' say whether the router was trained on the fee at the tokens of each problem or at the mean tokens, and ``price, answer'' is the rule that uses one query together with the price.}\label{tab:informed}\footnotesize\setlength{\tabcolsep}{3pt}\begin{tabular}{lrrrrrrrr}\toprule
 & & & \multicolumn{4}{c}{Saving} & \multicolumn{2}{c}{Minus price only}\\\cmidrule(lr){4-7}\cmidrule(lr){8-9}
Router & Fee & Accuracy & 2 queries & all offers & price only & price, answer & all offers & price, answer\\\midrule
\multicolumn{9}{l}{\emph{New problems: earlier run and own fee}}\\
Small $\lambda$ & 2.27 & 90.0 & 3.4 & 7.2 & 13.2 & 15.2 & $-$6.0 [$-$11.5, 1.4] & 2.1 [$-$1.0, 5.7]\\
Medium $\lambda$ & 1.01 & 86.2 & 3.7 & 6.9 & 0.4 & 7.1 & 6.5 [3.5, 7.4] & 6.8 [3.4, 9.9]\\
Large $\lambda$ & 0.53 & 80.7 & 2.1 & 3.5 & $-$21.8 & $-$8.9 & 25.3 [19.0, 31.7] & 12.9 [7.3, 19.0]\\
\multicolumn{9}{l}{\emph{New problems: earlier run, mean fee}}\\
Small $\lambda$ & 2.86 & 90.6 & 4.9 & 8.9 & 20.1 & 18.3 & $-$11.2 [$-$16.5, $-$3.9] & $-$1.8 [$-$4.3, 0.5]\\
Medium $\lambda$ & 1.81 & 86.5 & 5.2 & 8.2 & 41.5 & 42.1 & $-$33.2 [$-$38.0, $-$28.1] & 0.7 [0.1, 1.4]\\
Large $\lambda$ & 0.68 & 78.9 & 2.5 & 4.4 & 19.1 & 18.6 & $-$14.7 [$-$18.0, $-$11.5] & $-$0.4 [$-$1.2, 0.5]\\
\multicolumn{9}{l}{\emph{New problems: own fee, no earlier run}}\\
Small $\lambda$ & 2.33 & 89.7 & 7.5 & 12.3 & 19.6 & 19.6 & $-$7.3 [$-$11.8, $-$2.3] & 0.0 [$-$2.8, 2.7]\\
Medium $\lambda$ & 1.05 & 86.0 & 0.6 & 4.9 & 5.8 & 5.7 & $-$0.9 [$-$6.2, 1.6] & $-$0.1 [$-$1.2, 1.1]\\
Large $\lambda$ & 0.57 & 77.7 & 3.1 & 5.6 & 11.3 & 10.9 & $-$5.7 [$-$8.0, $-$3.3] & $-$0.4 [$-$1.0, 0.3]\\
\multicolumn{9}{l}{\emph{New problems: neither, as in Table~\ref{tab:main}}}\\
Small $\lambda$ & 2.47 & 89.9 & 6.0 & 11.5 & 21.2 & 22.1 & $-$9.8 [$-$14.7, $-$4.0] & 0.9 [$-$1.8, 3.4]\\
Medium $\lambda$ & 1.30 & 87.1 & 8.4 & 10.5 & 15.8 & 15.3 & $-$5.3 [$-$7.6, $-$3.1] & $-$0.6 [$-$1.5, 0.6]\\
Large $\lambda$ & 0.61 & 77.8 & 2.5 & 4.5 & 16.6 & 16.7 & $-$12.2 [$-$14.4, $-$9.5] & 0.1 [$-$0.7, 0.8]\\
\multicolumn{9}{l}{\emph{Test problems: earlier run and own fee}}\\
Small $\lambda$ & 3.81 & 82.4 & 7.1 & 10.9 & 19.8 & 19.9 & $-$8.9 [$-$12.6, $-$4.8] & 0.1 [$-$0.6, 0.6]\\
Medium $\lambda$ & 1.62 & 74.6 & 5.3 & 9.6 & 2.7 & 12.2 & 6.9 [5.7, 8.3] & 9.5 [7.2, 11.7]\\
Large $\lambda$ & 0.67 & 63.9 & 2.2 & 4.0 & $-$20.8 & $-$0.2 & 24.7 [19.8, 30.1] & 20.6 [16.1, 25.4]\\
\multicolumn{9}{l}{\emph{Test problems, gpt-oss-120b as the served model: earlier run and own fee}}\\
Small $\lambda$ & 4.18 & 86.4 & 2.5 & 3.8 & 7.0 & 9.5 & $-$3.2 [$-$8.4, 1.8] & 2.5 [$-$0.7, 5.9]\\
Medium $\lambda$ & 1.91 & 77.8 & 0.5 & 2.1 & $-$0.4 & 2.6 & 2.5 [0.3, 4.9] & 2.9 [1.0, 5.1]\\
Large $\lambda$ & 1.10 & 69.6 & 1.9 & 4.0 & 2.6 & 5.1 & 1.4 [$-$1.2, 4.0] & 2.4 [0.6, 4.5]\\
\bottomrule\end{tabular}\end{minipage}\end{center}

\paragraph{Fit.}
The signal is the mean score of the router's probabilities at the question's own offer, minus its average over questions at that offer. For each action, least-squares slopes of the accuracy and of the relative fee on this signal are fitted on the other folds, over all offers. The predicted fee is the entry of the cost table times one plus the slope times the signal. The slopes are held fixed in the bootstrap. For the trained routers all slopes of the accuracy are negative in mathematics, and more so for cheap actions, and all slopes of the fee are positive. So these routers send harder problems to more effort, where effort gains more and costs more. In reading the predicted gain of the most accurate over the cheapest action varies by at most \(1.1\) points between questions (standard deviation) for every router, and the fitted slopes are mostly noise. For gpt-oss-120b using the answer is worse there by \(3.1\) \([0.8,5.8]\) points. A signal without information costs nothing in Theorem~\ref{thm:answer}, but its slopes must be estimated.

\section{Cloud jobs: setup and full results}\label{app:spot}

This appendix gives the thresholds of the spot price menus and the setup and results of the replay in Section~\ref{sec:menus}.

The nine types are c4, m4, and r4 in sizes large, xlarge, and 2xlarge. Offers are the last posted Linux prices \citep{pauley2026} at 12:00 UTC on 1, 4, \(\ldots\), 28 November 2026, with a uniform law. The cost of an action is price times eight nodes times the measured run time. We use the 13 of 18 workloads in the data that finished on all nine types with eight nodes. Each run time is a single published measurement \citep{hsu2018}. The zone in Table~\ref{tab:spot-thresholds} and in the comparison of three policies below is use1-az1. Over all six us-east-1 zones, the 78 values of \(\bar L\) are five (3 times), six (48), seven (26), and eight (1).

Table~\ref{tab:spot-thresholds} lists, for caps of two to four queries, the number of suboptimal deterministic policies with no improving cycle within the cap, and the largest saving attainable at one of them in percent of its cost. The last column is the attainable saving of the scheduler that picks each type with probability \(1/9\) at every price. For use1-az1, enumeration of full policies confirms \(L=\bar L\) for all 13 jobs. The offers, the jobs, and three policies were fixed before any cost table was computed. These policies (lowest hourly price, lowest price per core, and deepest discount from the monthly mean) are within \(0.35\%\) of the optimum at their own action frequencies for every job.
\begin{center}\begin{minipage}{\linewidth}\centering
\captionof{table}{Thresholds of 13 jobs on nine EC2 machine types. For each cap: suboptimal deterministic policies with no improving cycle within the cap, and the largest saving missed at one of them in percent of its cost. Last column: saving attainable, in percent, for the policy that picks every type with equal probability. Zone use1-az1.}\label{tab:spot-thresholds}
\small
\begin{tabular}{lrrrrrrrr}
\toprule
 & & \multicolumn{2}{c}{Two queries} & \multicolumn{2}{c}{Three} & \multicolumn{2}{c}{Four} & Random\\
\cmidrule(lr){3-4}\cmidrule(lr){5-6}\cmidrule(lr){7-8}
Job, input & \(\bar L\) & Policies & Missed & Policies & Missed & Policies & Missed & attainable\\
\midrule
Join, bigdata & 6 & 55,846 & 4.27 & 4,208 & 1.78 & 261 & 0.74 & 10.0\\
Join, huge & 6 & 48,572 & 3.73 & 3,336 & 1.54 & 156 & 0.62 & 10.4\\
k-means, bigdata & 6 & 48,248 & 3.00 & 3,909 & 1.24 & 208 & 0.52 & 10.3\\
k-means, huge & 6 & 49,598 & 3.82 & 2,613 & 1.30 & 226 & 0.62 & 11.2\\
Logistic regression, huge & 6 & 39,394 & 3.68 & 2,564 & 0.91 & 172 & 0.33 & 11.0\\
Naive Bayes, bigdata & 7 & 60,142 & 3.88 & 3,770 & 1.75 & 187 & 0.39 & 9.8\\
Naive Bayes, huge & 7 & 55,550 & 3.70 & 3,272 & 1.39 & 190 & 0.50 & 9.8\\
PageRank, bigdata & 6 & 57,698 & 4.19 & 4,121 & 1.75 & 243 & 0.66 & 10.0\\
PageRank, huge & 6 & 58,614 & 3.67 & 4,437 & 1.77 & 279 & 0.71 & 10.1\\
TeraSort, bigdata & 6 & 59,302 & 4.49 & 4,464 & 1.87 & 236 & 0.57 & 10.1\\
TeraSort, huge & 7 & 52,074 & 3.68 & 2,584 & 1.23 & 158 & 0.48 & 10.1\\
Word count, bigdata & 6 & 58,039 & 4.04 & 3,481 & 1.90 & 253 & 0.51 & 10.0\\
Word count, huge & 6 & 66,912 & 3.94 & 4,316 & 1.80 & 222 & 0.73 & 9.8\\
\bottomrule
\end{tabular}\end{minipage}
\end{center}

\paragraph{Recurring jobs in time order.}
Each job starts once per hour from 1 to 30 November, 720 runs, in each of the six zones, at the last posted prices. The score of a type is minus its measured run time. A type is dominated if another one is at least as fast and its run costs no more at every hour of the month. In 11 of the 78 pairs of a job and a zone only one type is left, and they are omitted. The discount is relative to the mean price so far. Table~\ref{tab:spot-runs} lists medians and ranges over the 67 pairs for each policy. ``Same hour'' takes, among the offered types no slower than the chosen one, the one whose run costs least at the prices of that hour. The start and the step of the multiplier rule were chosen on the mathematics menu before the rule was run on spot prices: \(\theta_1\) is the range of costs at the first run divided by \(D\), and \(\eta=3\theta_1/(D\sqrt T)\). The step uses the known number of runs. After the first day, the cumulative run time with the multiplier rule exceeds that of the policy by at most \(17\%\) at any run, and with reassignment by at most \(147\%\). In 20 random orders of the hours, reassignment lengthens the total by more than \(1\%\) in 11 to 63 cases, against 50 in time order. Table~\ref{tab:spot-runs} shows one of these orders.

We first ran the study with all nine types on offer. Then the multiplier rule lengthened the total run time in none of the 312 cases, and its median savings were \(2.8\), \(0.5\), \(28.6\), and \(36.3\%\) for the four policies. The replacement within the same hour already saves \(3.0\), \(0.6\), \(19.8\), and \(28.3\%\) there, so these numbers mainly show that dominated types were used.
\begin{center}\begin{minipage}{\linewidth}\centering\captionof{table}{Jobs that recur hourly for one month: median and range over the 67 pairs of a job and a zone. Savings are in percent of the policy's cost. Brackets: smallest and largest value. ``Hours shuffled'' is one random order of the hours.}\label{tab:spot-runs}\small\begin{tabular}{llrr}\toprule
Policy & Rule & Saving (\%) & Change of run time (\%)\\\midrule
Lowest price & Same hour & 0.0 [0.0, 16.8] & 0.0 [$-$39.6, 0.0]\\
 & Multiplier & $-$0.4 [$-$1.0, 16.8] & $-$0.6 [$-$40.6, 0.0]\\
 & Reassignment & 0.0 [0.0, 16.8] & 0.0 [$-$39.6, 0.0]\\
 & Reassignment, hours shuffled & 0.0 [0.0, 16.8] & 0.0 [$-$39.6, 0.0]\\\midrule
Lowest price per core & Same hour & 0.0 [0.0, 9.7] & 0.0 [$-$34.3, 0.0]\\
 & Multiplier & $-$0.2 [$-$1.0, 9.6] & $-$0.6 [$-$28.1, 2.3]\\
 & Reassignment & 0.0 [$-$0.4, 9.7] & 0.0 [$-$28.1, 4.5]\\
 & Reassignment, hours shuffled & 0.0 [0.0, 9.7] & 0.0 [$-$28.1, 0.3]\\\midrule
Deepest discount & Same hour & 0.0 [0.0, 12.9] & $-$0.1 [$-$34.3, 0.0]\\
 & Multiplier & 3.8 [$-$0.2, 27.1] & $-$0.4 [$-$15.8, 3.5]\\
 & Reassignment & 1.8 [$-$16.0, 27.1] & $-$1.3 [$-$28.5, 56.2]\\
 & Reassignment, hours shuffled & 5.1 [$-$0.6, 27.5] & $-$0.2 [$-$8.0, 3.1]\\\midrule
Random & Same hour & 1.8 [0.0, 11.7] & $-$2.9 [$-$46.9, 0.0]\\
 & Multiplier & 8.9 [$-$0.4, 32.1] & $-$0.8 [$-$27.9, 0.2]\\
 & Reassignment & 9.8 [$-$11.2, 32.4] & $-$1.5 [$-$48.6, 27.8]\\
 & Reassignment, hours shuffled & 11.3 [1.7, 32.3] & $-$0.1 [$-$7.8, 2.3]\\
\bottomrule\end{tabular}\end{minipage}\end{center}

\end{document}